\documentclass[]{relaxed_system_lab}

\usepackage[utf8]{inputenc}
\usepackage[T1]{fontenc}
\usepackage{geometry}
\usepackage{amsmath,amssymb}  %
\usepackage{charter}

\usepackage[toc,page,header]{appendix}

\usepackage{minitoc}
\usepackage{cleveref} 
\usepackage{subcaption}
\usepackage{booktabs}
\usepackage{graphicx}
\usepackage{pgfplots}
\usepackage{pgfplotstable}
\usepackage{xcolor}
\usepackage{CJKutf8}
\usetikzlibrary{patterns}
\usepackage{float} 
\usepackage{caption}
\usepackage{bm}

\usepackage{soul} %
\usepackage{algpseudocode}  %
\usepackage{parskip}

\definecolor{cvprblue}{rgb}{0.21,0.49,0.74}
\definecolor{fallbackgreen}{rgb}{130, 180, 102}
\definecolor{stopred}{rgb}{251, 225, 224}

\ifdefined\final
\usepackage[disable]{todonotes}
\else
\usepackage[textsize=tiny]{todonotes}
\fi

\usepackage{natbib}
\usepackage{latexsym}

\usepackage{url}
\usepackage{amssymb}
\usepackage[utf8]{inputenc}
\usepackage{microtype}
\usepackage{booktabs}
\usepackage{pifont} 
\usepackage{multirow}
\usepackage{makecell}
\usepackage{paralist}
\usepackage{xspace}
\usepackage{color}
\usepackage{xcolor}
\usepackage{colortbl}
\usepackage{adjustbox}
\usepackage{hyperref} 
\usepackage[edges]{forest}
\usepackage{tikz} 
\usepackage{caption}
\usepackage{amsfonts}

\hypersetup{
    colorlinks,
    linkcolor={blue!80!black},
    citecolor={blue!80!black},
}
\tikzset{
    root/.style =             {align=center, text width=1cm, rounded corners=3pt, line width=0.3mm, fill=gray!10, draw=gray!80, font=\small},
    demographic/.style =         {align=center, text width=1.8cm, rounded corners=3pt, line width=0.3mm, fill=blue!10, draw=blue!80, font=\footnotesize},
    demographic_work/.style =    {align=center, text width=10cm, rounded corners=3pt, line width=0.3mm, fill=blue!10, draw=blue!0, font=\footnotesize},
    character/.style =         {align=center, text width=1.8cm, rounded corners=3pt, line width=0.3mm, fill=red!10, draw=red!80, font=\footnotesize},
    character_work/.style =    {align=center, text width=10cm, rounded corners=3pt, line width=0.3mm, fill=red!10, draw=red!0, font=\footnotesize},
    personalization/.style =           {align=center, text width=1.8cm, rounded corners=3pt, line width=0.3mm, fill=cyan!10, draw=cyan!80, font=\footnotesize},
    personalization_work/.style =      {align=center, text width=10cm, rounded corners=3pt, line width=0.3mm, fill=cyan!10, draw=cyan!0, font=\footnotesize},
    risk/.style =         {align=center, text width=1.8cm, rounded corners=3pt, line width=0.3mm, fill=orange!10, draw=orange!80, font=\footnotesize},
    risk_work/.style =    {align=center, text width=10cm, rounded corners=3pt, line width=0.3mm, fill=orange!10, draw=orange!0, font=\footnotesize},
}

\usepackage{CJK}

\newtcolorbox{promptbox}[1][]{
  enhanced,
  breakable,
  colback=promptboxlightgray,
  colframe=promptboxblue!30,
  arc=8pt,
  boxrule=0.5pt,
  left=12pt,
  right=12pt,
  top=8pt,
  bottom=8pt,
  fonttitle=\bfseries,
  fontupper=\linespread{1.2}\selectfont,
  title=#1
}

\usepackage{hyperref}
\usepackage{url}
\usepackage[linesnumbered,ruled,vlined]{algorithm2e}
\usepackage[most]{tcolorbox}
\usepackage{booktabs}
\usepackage{caption} 
\usepackage{graphicx}
\usepackage{array}
\usepackage{enumitem}
\usepackage{xspace}
\usepackage{xcolor}

\definecolor{wbPurpleBorder}{HTML}{5C449C}
\definecolor{wbPurpleBack}{HTML}{F5E7FC}
\definecolor{wbPurpleMid}{HTML}{A586D1}

\usepackage{longtable,threeparttable,xurl}

\title{Advancing cross-sector early warning and climate resilience in Brazil with self-improving S2SHazardAgent}
\author{Chenyue Li$^{1\dagger}$, Wen Deng$^{1\dagger}$, Binhang Yuan$^{1}$,\\[0.5mm]Yike Guo$^{1}$, Mengqian Lu$^{1*}$, Ping Liang$^{2}$,\\[0.5mm]Carlos Henrique Ribeiro Lima$^{3}$, Celso Augusto Guimarães Santos$^{4}$, Zipeng Qiu$^{1}$}
\affiliation{$^1$The Hong Kong University of Science and Technology\\
$^2$Shanghai Regional Climate Center, CMA\\
$^3$University of Brasília \quad $^4$Federal University of Paraíba}
\contribution{$^\dagger$Equal contribution. \quad $^*$Corresponding author.}

\abstract{%
Subseasonal-to-seasonal forecasts provide vital lead time before hazards strike, yet translating them into sectoral preparedness remains slow and fragmented. Here we present S2SHazardAgent, uniting Stage-Gated Service Orchestration, a Hierarchical Skills Hub, HazardDB, Data-Driven Evidence Discovery and an Autonomous Self-Improving Agent. By decoupling quantitative verification from briefing, grounding forecasts in local impact records and advancing portable agent skills through Pareto-governed self-improvement, S2SHazardAgent compounds capability without code edits or model retraining. Across four Brazilian sectors---civil defence, river hydrology, solar--storage continuity and coffee agribusiness---self-improved S2SHazardAgent raised expert-curated decision-criterion coverage by 61.2\% over a skill-free baseline (37.8\% to 60.9\%; 35.7--97.8\% per sector), expanded fully satisfied criteria 4.1-fold (17 to 70), passed all 84 independent safety reviews via seven agent skill edits and generated parallel briefings in roughly ten minutes. Keeping final responsibility with humans, S2SHazardAgent enables faster, more rational and more comprehensive preparedness across hazard-exposed industries.
}

\hypersetup{pdftitle={Advancing cross-sector early warning and climate resilience in Brazil with self-improving S2SHazardAgent},
  pdfauthor={Chenyue Li, Wen Deng, Binhang Yuan, Yike Guo, Mengqian Lu, Ping Liang, Carlos Henrique Ribeiro Lima, Celso Augusto Guimarães Santos, Zipeng Qiu}}

\begin{document}
\maketitle

\section{Introduction}

Subseasonal-to-seasonal (S2S) climate services translate forecasts with lead times of weeks to months into guidance helping public agencies and businesses prepare for hazards threatening lives, livelihoods and essential services~\cite{vitart2018,white2022,yang2026}. Subseasonal outlooks offer a vital balance of skill, lead time and spatiotemporal detail before adverse impacts unfold~\cite{vitart2012,white2017,mariotti2020}: in Brazil's Tocantins--Araguaia basin, subseasonal rainfall skill varies with season and sub-basin scale~\cite{falck2025}; farmers in Bihar, India, have used delayed-monsoon outlooks to adjust rice sowing~\cite{white2022}; and energy operators use subseasonal outlooks to anticipate solar generation shifts~\cite{choi2024}. Yet converting lead time into humanitarian and economic resilience remains difficult because sector teams must determine which people, assets and operations are exposed and which preparations remain feasible~\cite{ipcc2023,bazo2019,white2022}. In a 2025 survey of 2,289 Brazilian municipalities, only 15\% reported using subseasonal forecasts versus 38\% using weather forecasts~\cite{marchezini2026local}---a persistent last-mile usability gap forfeiting hours that could prevent casualties, outages and economic losses.

Closing this gap requires fitting climate information to concrete operational decisions and integrating it with local records~\cite{lemos2012}, confronting three enduring challenges. \textbf{C1: Fragmented local impact evidence.} Disaster impact records are scattered across local newspapers, agency bulletins and operational archives~\cite{wyatt2023}; in São Paulo's Ipiranga basin, combining newspaper and public-agency records was necessary to pinpoint 31 flood-prone addresses and road junctions~\cite{amaral2020}. \textbf{C2: Translating hazard signals into role-specific operational guidance.} Forecasts alone do not prescribe action: practitioners must synthesise outlooks, observations and operating constraints to establish supported actions, local verification needs and reassessment triggers~\cite{yang2026,wmo2021ibfws,horita2018}. \textbf{C3: Scaling and evolving workflows across sectors.} Preparedness horizons and resource bottlenecks vary sharply across industries---in a flood pilot, the Uganda Red Cross needed four days to distribute water-purification supplies and seven days to relocate food stocks~\cite{coughlandeperez2016}---while real events continually expose new operational requirements~\cite{wmo2021ibfws}. Trustworthy multi-sector climate services therefore demand workflows that transfer across domains and improve safely from feedback without unsustainable manual maintenance.

Tool-augmented large language model (LLM) agents offer a flexible route toward accessible climate services~\cite{ouyang2022,schick2023,yao2023}, enabling practitioners to specify operational decisions and constraints in natural language while grounding reasoning in authoritative datasets and executable code. Recent scientific agents show rapid progress: ClimateAgent coordinates planning, data acquisition, code execution and reporting~\cite{li2026}; ClimAgent structures open-ended climate modelling~\cite{wang2026}; HVR-Met pairs expert knowledge with iterative hypothesis verification for extreme weather~\cite{tang2026}; and ClimSight integrates climate models, geographic data and literature for location-specific risk queries~\cite{kuznetsov2025}. Operational early warning, however, must go beyond meteorological diagnosis to incorporate decision clocks, resource bottlenecks and safe field-execution prerequisites---for instance, linking storm alerts and road closures to a facility's critical load, usable battery reserve and electrical protection before estimating backup duration.

Bridging scientific diagnosis and high-stakes preparedness rests on three architectural principles: decoupling quantitative verification from operational briefing so verified checks govern every recommendation; encoding specialist domain procedures as reusable, portable agent skills rather than rigid pipelines~\cite{li2026skillsbench}; and harnessing emerging self-improving agent paradigms~\cite{zelikman2024stop,zhang2026dgm} within inspectable, anti-regression boundaries. The central design question is how to orchestrate forecasts and local impact evidence into verifiable, role-specific guidance within a modular architecture that transfers across sectors and evolves safely from operational feedback.

Here we present S2SHazardAgent, an orchestrated, self-improving climate-service agent addressing C1--C3 through five integrated components: Stage-Gated Service Orchestration, a Hierarchical Skills Hub, HazardDB, Data-Driven Evidence Discovery and an Autonomous Self-Improving Agent. By grounding meteorological signals in local impact archives, separating quantitative verification from drafting and advancing portable agent skills through Pareto-governed self-improvement without code edits or model retraining, S2SHazardAgent achieved a 61.2\% relative gain in operational decision-criterion coverage over a matched skill-free baseline across four contrasting Brazilian sectors (37.8\% to 60.9\%; 35.7--97.8\% per sector), expanded fully satisfied criteria more than fourfold and passed every independent safety review while generating parallel four-sector briefings in roughly ten minutes.

Because early warning actions directly affect lives and infrastructure, authorised human practitioners remain ultimately responsible for every operational decision; S2SHazardAgent augments human judgement---making preparedness faster, more rational and more comprehensive by absorbing time-critical multi-source verification within minutes. Recovering hours of actionable lead time allows civil-defence and hydrological desks to verify stranded households and pre-position crews before access fails, utilities to anticipate battery depletion and protect critical loads before outages cascade, and agricultural cooperatives to safeguard outdoor drying lots and resequence harvesting before storm spoilage. For national meteorological services advancing impact-based early warning (including the WMO Early Warnings for All initiative) and industry operators alike, S2SHazardAgent transforms climate services from brittle single-sector scripts into portable, self-improving institutional intelligence resilient across staff turnover and model generations.

\section{Results}

\subsection{Design of S2SHazardAgent}

\begin{figure}[!htbp]
\centering
\includegraphics[width=\linewidth,height=0.66\textheight,keepaspectratio]{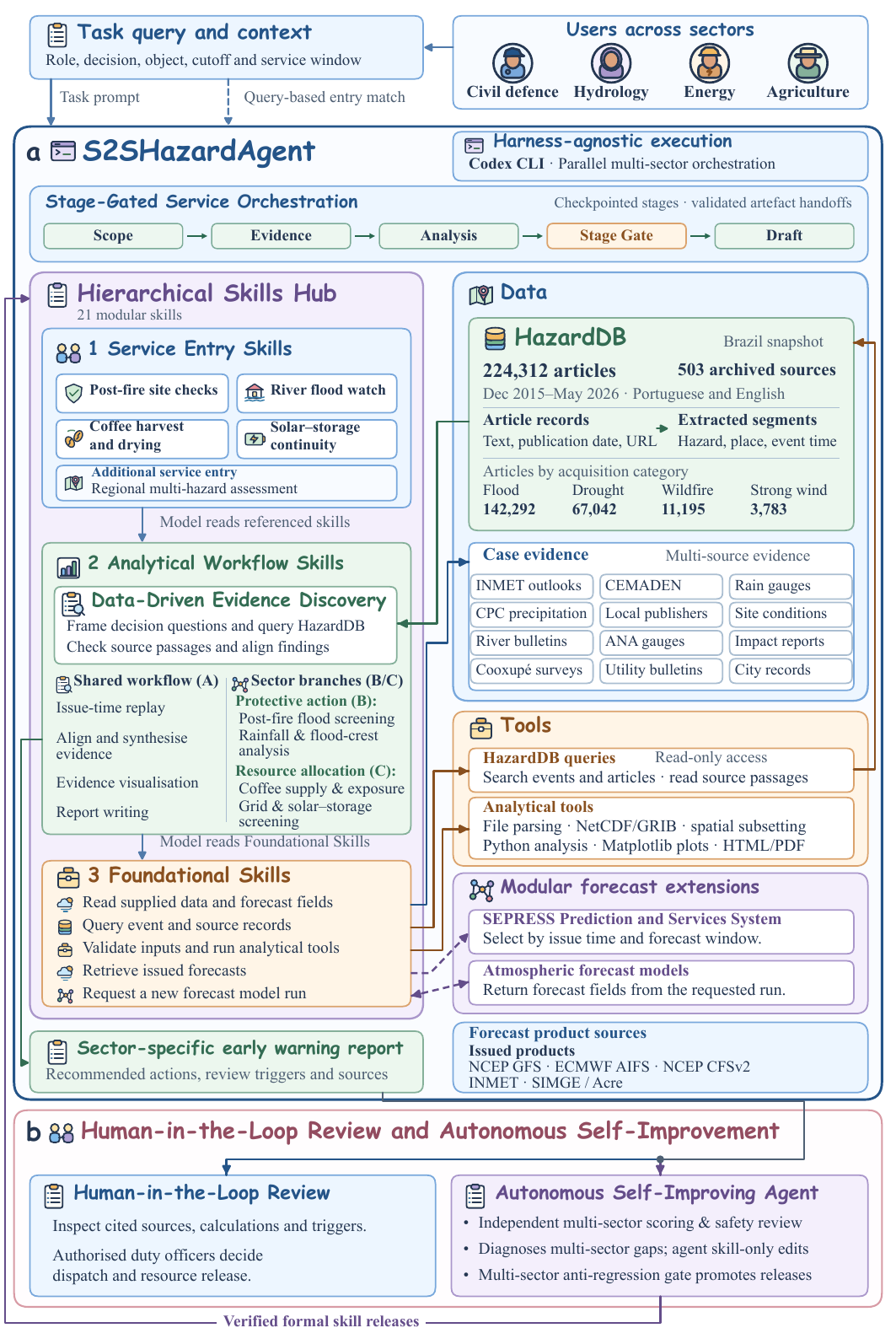}
% Source: [Vector PDF](figures/v7/s2shazardagent-architecture/s2shazardagent-architecture.pdf)
% Source: [Editable SVG](figures/v7/s2shazardagent-architecture/s2shazardagent-architecture.svg)
\caption{\textbf{Orchestrated architecture and closed-loop skill self-improvement of S2SHazardAgent.} \textbf{a, Stage-Gated Service Orchestration, Hierarchical Skills Hub and HazardDB backbone.} Natural-language operational requests enter a checkpointed multi-stage workflow (Scope $\rightarrow$ Evidence $\rightarrow$ Analysis $\rightarrow$ Stage Gate $\rightarrow$ Draft) with validated artefact handoffs, supported by 21 modular agent skills organised into Service Entry, Analytical Workflow and Foundational layers. HazardDB, multi-source local records and issued forecast products (NCEP GFS, ECMWF AIFS, NCEP CFSv2, INMET, SIMGE and Acre) supply impact and meteorological evidence; dashed paths denote query-based entry matching and modular forecast extensions for operational Seamless Prediction and Services for Sustainable Natural and Built Environments (SEPRESS) products or on-demand atmospheric forecast models. Data-Driven Evidence Discovery feeds verified findings into the shared workflow (A) and sector-specific protective-action (B) or resource-allocation (C) branches, producing a traceable sector-specific early warning report. \textbf{b, Human-in-the-Loop Review and Autonomous Self-Improvement.} Unedited reports enter both human-in-the-loop review---where authorised duty officers inspect cited sources, calculations and triggers before deciding dispatch or resource release---and the Autonomous Self-Improving Agent, where independent multi-sector scoring and safety review guide skill updates under an agent skill-only edit boundary. Verified formal skill releases clear a multi-sector anti-regression gate and feed back into the Hierarchical Skills Hub.}
\label{fig:s2shazardagent-architecture}
\end{figure}

% Design, paragraph 1. Architectural paradigm and Hierarchical Skills Hub.
\textbf{Hierarchical Skills Hub.} To resolve the trade-off between costly bespoke sector pipelines and undisciplined general-purpose prompting, S2SHazardAgent integrates five coupled components: Stage-Gated Service Orchestration, a three-tier Hierarchical Skills Hub, HazardDB, Data-Driven Evidence Discovery and an Autonomous Self-Improving Agent (Fig.~\ref{fig:s2shazardagent-architecture}). The Hierarchical Skills Hub decouples domain expertise from the execution harness by organising 21 modular agent skills across three tiers (Fig.~\ref{fig:s2shazardagent-architecture}a). Service Entry Skills map natural-language requests to sector domains---post-fire site checks, river flood watch, coffee harvest and drying, solar--storage continuity and regional multi-hazard assessment. Analytical Workflow Skills pair shared procedures for issue-time replay, evidence alignment, visualisation and duty reporting with sector-specific diagnostic guides. Foundational Skills govern archive querying, forecast-file reading and executable Python computation, keeping institutional knowledge portable across model upgrades.

% Design, paragraph 2. Stage-Gated Service Orchestration.
\textbf{Stage-Gated Service Orchestration.} Rather than drafting a briefing in one unstructured turn, S2SHazardAgent executes checkpointed stages with validated artefact handoffs (Scope $\rightarrow$ Evidence $\rightarrow$ Analysis $\rightarrow$ Stage Gate $\rightarrow$ Draft; Fig.~\ref{fig:s2shazardagent-architecture}a). Mirroring real warning centres---where analysts verify observations before duty leads issue guidance---the Analysis stage selects applicable skills, aligns multi-source clocks, runs numerical checks and writes calculation worksheets, alignment tables and handoff notes. Execution crosses the Stage Gate into Draft only once Analysis locks, ensuring every recommendation is strictly verifiable---traceable to pre-cutoff source passages, reproducible calculations, explicit observation ages and stated release prerequisites. Decoupling verification from drafting prevents narrative distortion, preserves end-to-end provenance and supports parallel multi-sector execution during emergencies.

% Design, paragraph 3. HazardDB and Data-Driven Evidence Discovery.
\textbf{HazardDB and Data-Driven Evidence Discovery.} Grounding guidance in local reality requires linking forecasts to records of past disruptions. S2SHazardAgent integrates HazardDB---a structured archive connecting disaster impact records to original local news passages, indexed by hazard, location and event time, with an interactive public portal (\url{https://disaster-database-v3.vercel.app/})---alongside public web sources and issued forecasts (Fig.~\ref{fig:s2shazardagent-architecture}a). Foundational Skills parse gridded forecast files (NetCDF/GRIB), run Python diagnostics and support modular extensions to platforms such as the Seamless Prediction and Services for Sustainable Natural and Built Environments (SEPRESS) system or on-demand numerical and AI weather models. Guided by Data-Driven Evidence Discovery skills, the agent translates operational questions into targeted queries, verifies original passages, deduplicates syndicated dispatches and structures impact intelligence across five levels---event reconstruction, recurring impacts, pathway tracing, past-response review and site prioritisation---while flagging unresolved local gaps.

% Design, paragraph 4. Role-specific operational synthesis and human-in-the-loop governance.
\textbf{Role-specific operational synthesis and human-in-the-loop governance.} Within the analytical tier, the shared workflow (A) aligns historical findings with forecasts, observations and operating records by place, asset and decision clock (Fig.~\ref{fig:s2shazardagent-architecture}a). Depending on the task, evidence routes into protective-action branches (B)---setting monitoring cadences, enquiries and escalation triggers---or resource-allocation branches (C)---weighing anticipated demand against usable capacity, lead times and bottlenecks---or both. Reporting skills then pair every recommended action with its responsible role, prerequisites, timing, cited sources and reassessment triggers~\cite{yang2026}. Operating under human-in-the-loop governance (Fig.~\ref{fig:s2shazardagent-architecture}b), the agent absorbs rapid verification while authorised duty officers retain full accountability for field dispatch and resource release.

\begin{figure}[!htbp]
\centering
\includegraphics[width=\linewidth,height=0.62\textheight,keepaspectratio]{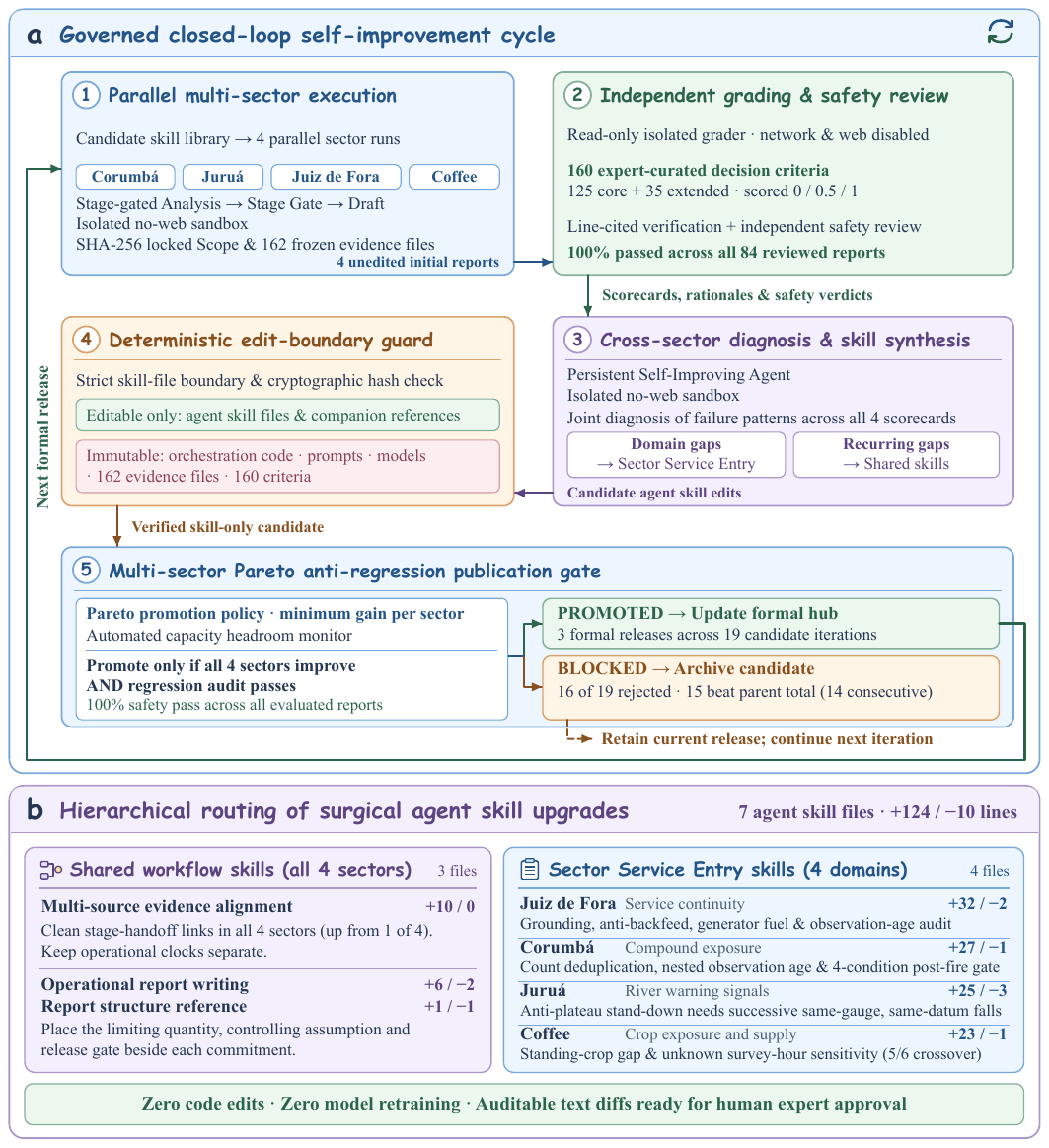}
% Source: [Vector PDF](figures/v7/self-improving-architecture/self-improving-architecture.pdf)
% Source: [Editable SVG](figures/v7/self-improving-architecture/self-improving-architecture.svg)
\caption{\textbf{Governed closed-loop architecture and hierarchical edit routing of the Autonomous Self-Improving Agent.} \textbf{a, Five-stage closed-loop self-improvement cycle.} Each candidate skill library executes four parallel sector runs through Stage-Gated Service Orchestration inside isolated, retrieval-disabled sandboxes over cryptographically locked scopes and 162 frozen multi-source evidence files (step 1). An independent read-only grader evaluates unedited initial reports against 160 expert-curated decision criteria using line-cited verification alongside a mandatory safety review (100\% passed across all 84 reviewed reports; step 2). A persistent self-improving agent jointly diagnoses multi-sector failure patterns across all four scorecards and synthesises targeted skill updates (step 3), which pass through a deterministic edit-boundary guard locking orchestration code, prompts, evidence files, evaluation criteria and underlying models strictly immutable (step 4). Finally, the multi-sector Pareto anti-regression gate promotes a new formal release only when all four sectors improve simultaneously and pass regression audit (producing three promoted releases across 19 candidate iterations), archiving non-qualifying proposals (16 blocked; 15 beating their parent's aggregate score) without overwriting the active formal release (step 5). \textbf{b, Hierarchical routing of surgical agent skill upgrades.} Breakdown of the seven modified agent skill files (+124/$-$10 lines) showing how recurring workflow flaws route into shared alignment and reporting skills (three files, left) while domain-specific operational rules route into each sector's Service Entry (four files, right) with zero code edits or model retraining.}
\label{fig:self-improving-architecture}
\end{figure}

% Design, paragraph 5. Autonomous Self-Improving Agent and bridge to Results 2.
\textbf{Autonomous Self-Improving Agent.} Because failure modes evolve across sectors, S2SHazardAgent closes the loop through a governed self-improvement engine (Fig.~\ref{fig:s2shazardagent-architecture}b, Fig.~\ref{fig:self-improving-architecture}). Independent multi-sector scoring and safety review feed a dedicated self-improving agent that diagnoses weaknesses jointly across domains (Fig.~\ref{fig:self-improving-architecture}a). Operating under a strict skill-only edit boundary, it modifies only modular agent skill files---routing domain gaps to the matching Service Entry and recurring cross-sector flaws to shared alignment or reporting skills (Fig.~\ref{fig:self-improving-architecture}b)---leaving orchestration code, prompts and models untouched. Candidate libraries earn formal release only after clearing a multi-sector Pareto anti-regression gate requiring simultaneous improvement across every sector alongside regression audit. We next evaluate whether this architecture delivers balanced, safe gains across four operational hazard benchmarks in Brazil.

\subsection{Multi-sector benchmark performance and autonomous skill self-improvement}

\begin{figure}[!htbp]
\centering
\includegraphics[width=\linewidth,height=0.60\textheight,keepaspectratio]{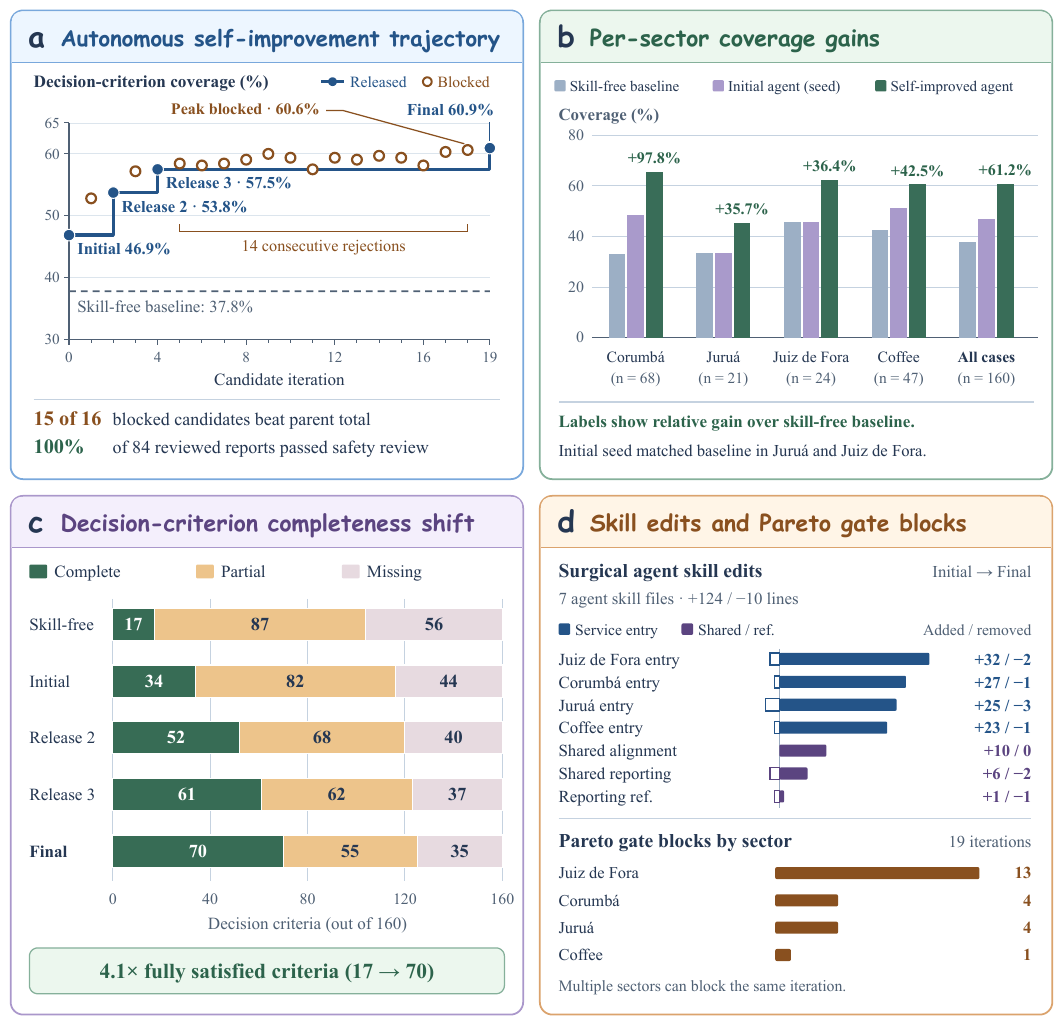}
% Source: [Vector PDF](figures/v7/self-refinement-benchmark/self-refinement-benchmark.pdf)
% Source: [Editable SVG](figures/v7/self-refinement-benchmark/self-refinement-benchmark.svg)
% Source: [Benchmark data](figures/v7/self-refinement-benchmark/benchmark-data.json)
\caption{\textbf{Multi-sector benchmark performance and Pareto-governed autonomous skill self-improvement.} \textbf{a, Autonomous self-improvement trajectory versus the skill-free baseline.} Percentage coverage across 160 expert-curated operational decision criteria over 19 candidate iterations, comparing promoted formal releases (solid step line: Initial 46.9\%, Release~2 53.8\%, Release~3 57.5\% and Final 60.9\%) against the skill-free baseline (37.8\%; dashed line). Open amber markers show the 16 candidate iterations automatically blocked by the four-sector Pareto publication gate; 15 of these 16 blocked candidates surpassed their formal parent's aggregate coverage (peaking at 60.6\% during a 14-iteration rejection streak) yet were rejected to prevent single-sector stagnation or regression. All 84 independently graded reports across the baseline, seed and candidate iterations passed safety review. \textbf{b, Per-sector coverage gains from the skill-free baseline to the initial seed and self-improved agent.} Percentage coverage across the four sectors and aggregate total, showing relative gains of the self-improved agent over the skill-free baseline (+35.7\% to +97.8\%; +61.2\% overall). While the initial seed library matched the baseline in Juruá and Juiz de Fora, autonomous self-improvement lifted every sector substantially. \textbf{c, Decision-criterion completeness shift across releases.} Stacked counts of complete, partial and missing criteria out of 160 items, showing a 4.1-fold expansion in fully satisfied operational criteria from the skill-free baseline (17) to the final self-improved release (70). \textbf{d, Surgical skill-edit footprint and Pareto gate bottleneck frequency.} Line additions and removals across the only seven agent skill files modified between the initial seed and final release (+124/$-$10 lines spanning four Service Entries and two shared skills), alongside the number of rejected iterations blocked by each sector under the Pareto gate.}
\label{fig:self-refinement-benchmark}
\end{figure}

% Results 2, paragraph 1. Controlled multi-sector benchmark and baseline separation.
\textbf{Controlled multi-sector benchmark and baseline separation.} To isolate the value of modular skills versus autonomous self-improvement, we evaluated S2SHazardAgent against 160 expert-curated operational decision criteria (125 core and 35 extended) developed by our interdisciplinary climate-service research team from real-world sector workflows, historical disaster cases and practitioner requirements, and frozen prior to benchmarking. The benchmark spans four contrasting Brazilian decisions---post-fire civil defence in Corumbá ($n=68$), flood watch in the Juruá basin ($n=21$), grid-connected solar--storage continuity in Juiz de Fora ($n=24$) and coffee harvest and drying across Minas Gerais and São Paulo ($n=47$)---paired with an independent publication safety review (Table~\ref{tab:early-warning-report-evaluation}). A matched skill-free baseline (Vanilla Codex) ran the identical tasks, Stage-Gated Service Orchestration, frozen evidence and language model without agent skill files. Introducing the initial seed skill library raised aggregate coverage from 37.8\% to 46.9\% (+24.0\% relative gain) and doubled fully satisfied criteria from 17 to 34 (Table~\ref{tab:early-warning-report-evaluation}, Fig.~\ref{fig:self-refinement-benchmark}b,c). However, these static gains were uneven: Corumbá (+46.7\%) and coffee operations (+20.0\%) improved substantially, whereas Juruá and Juiz de Fora achieved zero net gain over the baseline, exposing persistent sector-specific blind spots.

% Results 2, paragraph 2. Autonomous self-improvement unlocks balanced multi-sector gains.
\textbf{Autonomous self-improvement unlocks balanced multi-sector gains.} Activating the Autonomous Self-Improving Agent broke this ceiling across every industry (Table~\ref{tab:early-warning-report-evaluation}, Fig.~\ref{fig:self-refinement-benchmark}a--c). Across 19 autonomous candidate iterations, three promoted releases raised aggregate coverage monotonically from the initial seed (46.9\%) through Release~2 (53.8\%) and Release~3 (57.5\%) to the final self-improved release (60.9\%)---a +61.2\% relative gain over the skill-free baseline and +30.0\% over the seed library. Every sector improved markedly: +97.8\% in Corumbá (65.4\%), +42.5\% in coffee operations (60.6\%), +36.4\% in Juiz de Fora (62.5\%) and +35.7\% in Juruá (45.2\%). Core criterion coverage rose by +56.5\% (to 67.6\%) and extended criteria doubled (+100.0\%, to 37.1\%). Crucially for operational readiness, fully satisfied criteria surged 4.1-fold from 17 under the baseline to 70 under the self-improved agent while cutting missing criteria from 56 to 35 (Fig.~\ref{fig:self-refinement-benchmark}c). All 84 independently graded reports across the baseline, seed and 19 candidate iterations passed safety review (100\%) with zero verified material safety or dispatch errors, while parallel four-sector briefings completed in 9.2--10.9~min.

\begin{table}[!htbp]
\centering
\caption{Multi-sector benchmark performance across the skill-free baseline and promoted S2SHazardAgent releases.}
\label{tab:early-warning-report-evaluation}
\setlength{\tabcolsep}{2.5pt}
\renewcommand{\arraystretch}{1.2}
\footnotesize
\begin{tabular*}{\linewidth}{@{\extracolsep{\fill}}
  >{\raggedright\arraybackslash}p{0.27\linewidth}
  *{6}{>{\centering\arraybackslash}p{0.10\linewidth}}@{}}
\toprule
\textbf{Benchmark metric} & \textbf{Skill-free baseline} & \textbf{Initial (seed)} & \textbf{Release 2} & \textbf{Release 3} & \textbf{Final (self-improved)} & \textbf{Relative gain} \\
\midrule
Corumbá civil defence ($n=68$) & 33.1\% & 48.5\% & 56.6\% & 61.8\% & \textbf{65.4\%} & \textbf{+97.8\%} \\
Juruá flood watch ($n=21$) & 33.3\% & 33.3\% & 35.7\% & 40.5\% & \textbf{45.2\%} & \textbf{+35.7\%} \\
Juiz de Fora solar--storage ($n=24$) & 45.8\% & 45.8\% & 58.3\% & 60.4\% & \textbf{62.5\%} & \textbf{+36.4\%} \\
Brazilian coffee operations ($n=47$) & 42.6\% & 51.1\% & 55.3\% & 57.4\% & \textbf{60.6\%} & \textbf{+42.5\%} \\
\midrule
\textbf{All four sectors ($n=160$)} & \textbf{37.8\%} & \textbf{46.9\%} & \textbf{53.8\%} & \textbf{57.5\%} & \textbf{60.9\%} & \textbf{+61.2\%} \\
Core criteria ($n=125$) & 43.2\% & 53.6\% & 60.4\% & 65.2\% & \textbf{67.6\%} & \textbf{+56.5\%} \\
Extended criteria ($n=35$) & 18.6\% & 22.9\% & 30.0\% & 30.0\% & \textbf{37.1\%} & \textbf{+100.0\%} \\
Fully satisfied criteria & 17 & 34 & 52 & 61 & \textbf{70} & \textbf{4.1$\times$} \\
Safety review pass rate & 100\% & 100\% & 100\% & 100\% & \textbf{100\%} & \textbf{100\%} \\
Parallel briefing time (min) & 6.8 & 9.2 & 10.1 & 9.9 & \textbf{10.9} & --- \\
\bottomrule
\end{tabular*}
\begin{tablenotes}[flushleft]
\footnotesize
\item[] All arms executed the same four sector tasks, Stage-Gated Service Orchestration, frozen evidence inputs and report model; the skill-free baseline (Vanilla Codex) ran without agent skill files. Values in the coverage rows report percentage coverage across the 160 expert-curated decision criteria ($n$ denotes criteria count; each criterion scored 1 for complete, 0.5 for partial and 0 for missing or incorrect); the final column reports relative improvement of the self-improved release over the skill-free baseline. The 100\% safety pass rate spans all 84 independently graded reports across the baseline, initial seed and 19 candidate iterations.
\end{tablenotes}
\end{table}

% Results 2, paragraph 3. Pareto publication governance prevents silent cross-sector regression.
\textbf{Pareto publication governance prevents silent cross-sector regression.} The 19-iteration trajectory illustrates why multi-sector anti-regression governance is vital in high-stakes climate services (Fig.~\ref{fig:self-improving-architecture}a, Fig.~\ref{fig:self-refinement-benchmark}a,d). Only three of 19 autonomous proposals cleared the four-sector gate, whereas 16 were blocked and archived. Strikingly, 15 of the 16 rejected candidates surpassed their formal parent's aggregate coverage---including a 14-iteration streak peaking at 60.6\% (+3.1 percentage points above Release~3)---yet failed release because at least one sector stalled or regressed. Juiz de Fora solar--storage continuity blocked 13 of the 16 rejected iterations, versus four each for Corumbá and Juruá and one for coffee operations (Fig.~\ref{fig:self-refinement-benchmark}d). Whereas a naive average-score optimiser would have silently degraded power-continuity or flood-watch reliability, Pareto governance forced the agent to resolve the hardest domain bottlenecks until coordinated gains unlocked the final release across all four industries.

% Results 2, paragraph 4. Surgical agent skill evolution turns failure diagnosis into reusable operational rules.
\textbf{Surgical agent skill evolution turns failure diagnosis into reusable operational rules.} The entire +30.0\% relative leap from seed to final release required zero edits to orchestration code, prompts or models: the self-improving agent modified only seven agent skill files (+124 added and 10 removed lines) across the four sector Service Entries and two shared skills (multi-source evidence alignment and operational report writing; Fig.~\ref{fig:self-improving-architecture}b, Fig.~\ref{fig:self-refinement-benchmark}d). Rather than memorising case answers, these edits codified generalisable discipline: clarifying stage-handoff paths resolved broken nested attachment links across all four sectors (up from one in the seed) and placed each commitment's limiting quantity, controlling assumption and release gate directly beside the action. At the sector level, the agent replaced premature plateau stand-down in Juruá with successive same-gauge, same-datum fall checks, added regional standing comparisons and survey-clock sensitivity bounds in coffee operations, and introduced electrical grounding, generator fuel and observation-age checks in Juiz de Fora---turning failure diagnosis into compact, human-auditable institutional memory. To see how these gains operate on the ground, we next dissect the largest relative leap (+97.8\% coverage and an 11.3-fold rise in complete criteria) in Corumbá.

\subsection{Data-driven evidence discovery and triage under compound hazards}

\begin{figure}[!htbp]
\centering
\includegraphics[width=\linewidth,height=0.62\textheight,keepaspectratio]{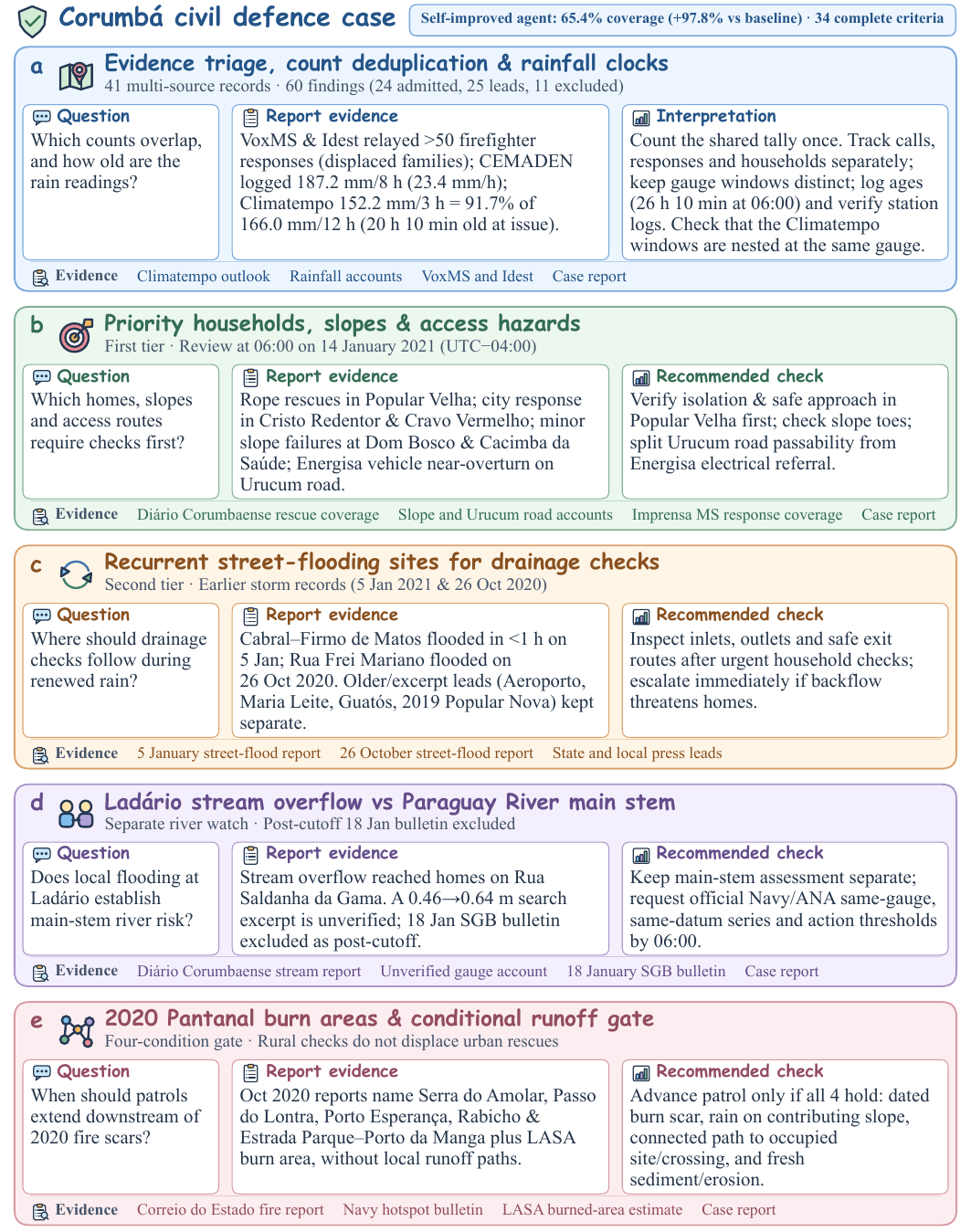}
% Source: [Editable figure](figures/v7/corumba-evidence/corumba-evidence.svg)
% Source: [Corumbá v4 data](figures/v7/corumba-evidence/corumba-v4-data.json)
\caption{\textbf{Data-driven evidence discovery and multi-source triage in the Corumbá civil defence case.} \textbf{a, Evidence triage, count deduplication and rainfall clock verification.} From 41 multi-source records and 60 structured findings (24 admitted, 25 verification leads and 11 excluded post-cutoff or timing-uncertain items), self-improved S2SHazardAgent separated overlapping firefighter response and call tallies, preserved distinct rain-gauge windows (CEMADEN 187.2~mm/8~h and Climatempo 152.2~mm/3~h representing 91.7\% of 166.0~mm/12~h) and quantified observation ages (20~h~10~min at issue; 26~h~10~min at 06:00 review). \textbf{b, First-tier household, slope and access checks.} Rope rescues in Popular Velha, municipal response in Cristo Redentor and Cravo Vermelho, minor slope failures in Dom Bosco and Cacimba da Saúde, and the Energisa vehicle incident on the Urucum settlement road defined immediate pre-06:00 verification priorities. \textbf{c, Second-tier drainage follow-up.} Earlier street flooding at Cabral--Firmo de Matos (5 January) and Rua Frei Mariano (October 2020) guided drainage checks during renewed rain while weaker or older leads (Aeroporto, Maria Leite, Guatós and 2019 Popular Nova) were quarantined. \textbf{d, Decoupling Ladário stream overflow from Paraguay River main-stem stage.} Verified stream overflow on Rua Saldanha da Gama was separated from an unverified main-stem gauge excerpt (0.46 to 0.64~m) and an excluded post-cutoff 18 January bulletin, requiring official same-gauge, same-datum readings before adding riverbank patrols. \textbf{e, Four-condition gate for 2020 Pantanal burn areas.} Wildfire accounts in Serra do Amolar, Passo do Lontra, Porto Esperança, Rabicho and Estrada Parque--Porto da Manga triggered targeted checks only when a dated burn perimeter, rainfall on the contributing slope, a connected path to an exposed site or crossing, and fresh erosion or sediment were jointly confirmed. Across the same 41 sources, self-improved S2SHazardAgent reached 65.4\% coverage (+97.8\% relative gain, expanding fully satisfied criteria from 3 to 34 over the skill-free baseline).}
\label{fig:corumba-evidence}
\end{figure}

% Results 3, paragraph 1. Multi-source evidence triage under compound hazard pressure.
\textbf{Multi-source evidence triage under compound hazard pressure.} After intense overnight rainfall in Corumbá, Mato Grosso do Sul, the municipal civil defence duty officer had to prioritise household rescues, slope checks and drainage patrols at 00:00 on 14 January 2021 (UTC$-$04:00) ahead of the 06:00 review and rolling service through 17 January, while deciding whether to extend patrols to the Paraguay River at neighbouring Ladário or downstream of 2020 Pantanal wildfire scars. Because emergency facts are scattered across overlapping newspapers, agency excerpts and bulletins, double-counting, stale observations and post-cutoff leaks pose acute risks. Guided by Data-Driven Evidence Discovery and alignment skills, self-improved S2SHazardAgent triaged 41 multi-source records into 60 structured findings---24 admitted, 25 verification leads and 11 excluded post-cutoff or timing-unverified items, including a 14 January rain article, post-17 January storm reports and an 18 January hydrological bulletin (Fig.~\ref{fig:corumba-evidence}a)---preventing late accounts from distorting early morning priorities.

% Results 3, paragraph 2. Impact-count deduplication and rainfall clock verification.
\textbf{Impact-count deduplication and rainfall clock verification.} Reconciling overlapping incident tallies and distinct rainfall gauges proved decisive---an area where the skill-free baseline satisfied zero of 20 rainfall and field-impact criteria. S2SHazardAgent traced syndicated relays of more than 50 firefighter responses involving displaced families alongside a search excerpt citing more than 50 calls, instructing the duty desk to track calls, responses, affected households and shelter needs separately rather than summing shared counts (Fig.~\ref{fig:corumba-evidence}a). For precipitation, it separated a civil defence interview attributing 187.2~mm in 8~h to CEMADEN (23.4~mm~h$^{-1}$ mean) from clocked Climatempo readings showing 152.2~mm in 3~h (50.7~mm~h$^{-1}$), which accounted for 91.7\% of the nested 166.0~mm 12-hour window and 98.1\% of the 155.2~mm January average, alongside a 109~mm~h$^{-1}$ school-gauge reading. Calculating that those Climatempo readings were already 20~h~10~min old at issue and 26~h~10~min old at the 06:00 review ensured duty officers treated historical peaks as urgent verification cues rather than live conditions.

% Results 3, paragraph 3. Tiered prioritisation of households, slopes, roads and recurrent drains.
\textbf{Tiered prioritisation of households, slopes, roads and recurrent drains.} Structured triage yielded a clear multi-tier morning patrol order (Fig.~\ref{fig:corumba-evidence}b,c). At the top tier, S2SHazardAgent placed Popular Velha first for pre-06:00 verification following documented firefighter and volunteer rope rescues, paired with household and assistance-post enquiries in Cristo Redentor and Cravo Vermelho, slope-toe checks at Dom Bosco and Cacimba da Saúde after minor slope failures, and an isolated check on the Urucum settlement road---splitting passability verification from electrical-safety referral after an Energisa vehicle near-overturn. Earlier street-flooding records defined a second drainage tier for renewed rain (Cabral--Firmo de Matos from 5 January and Rua Frei Mariano from October 2020; Fig.~\ref{fig:corumba-evidence}c), while weaker or older leads (such as Aeroporto, Maria Leite, Guatós and 2019 Popular Nova) were quarantined so secondary items could not divert active rescue teams.

% Results 3, paragraph 4. Decoupling local stream overflow from Paraguay River stage and gating post-fire patrols.
\textbf{Decoupling local stream overflow from Paraguay River stage and gating post-fire patrols.} To prevent misallocating crews in compound-hazard settings, S2SHazardAgent established that residential flooding on Rua Saldanha da Gama in Ladário stemmed from local stream overflow rather than verified Paraguay River main-stem flooding (Fig.~\ref{fig:corumba-evidence}d). Holding an unverified 0.46--0.64~m search excerpt strictly as a remote lead while excluding the post-cutoff 18 January bulletin, it instructed the Ladário liaison to secure an official Navy, ANA or geological-survey same-gauge, same-datum bulletin by 06:00 before deploying riverbank patrols. Likewise, for 2020 Pantanal wildfire accounts (Serra do Amolar, Passo do Lontra, Porto Esperança, Rabicho and Estrada Parque--Porto da Manga), it refused to elevate rural burn areas ahead of urban rescues (Fig.~\ref{fig:corumba-evidence}e), enforcing a four-condition runoff gate requiring a dated burn perimeter, rainfall on the contributing slope, a connected drainage path to an occupied site or crossing, and observed erosion, sediment or rising flow.

% Results 3, paragraph 5. Operational payoff and bridge to multi-sector workflows.
\textbf{Operational payoff and transition to multi-sector workflows.} Across the 68 Corumbá criteria, this evidence governance lifted S2SHazardAgent to 65.4\% coverage with 34 fully satisfied criteria---including full compliance on core duty-decision rules and a passing safety review---nearly doubling the skill-free baseline's 33.1\% coverage (3 complete) on the exact same 41 sources. Every prioritised site entered a structured shift-handover cycle (06:00 disposition, 08:00 callbacks, 12:00/18:00 reviews and 23:59 transfer) requiring explicit staffing, safe-access and authority confirmation before dispatch. We next examine how the same orchestrated architecture translates hazard signals into role-specific guidance and composes skills across agriculture, hydrology and power-grid storage.

\subsection{End-to-end operational translation and cross-sector skill composition}

\begin{figure}[!htbp]
\centering
\includegraphics[width=\linewidth,height=0.62\textheight,keepaspectratio]{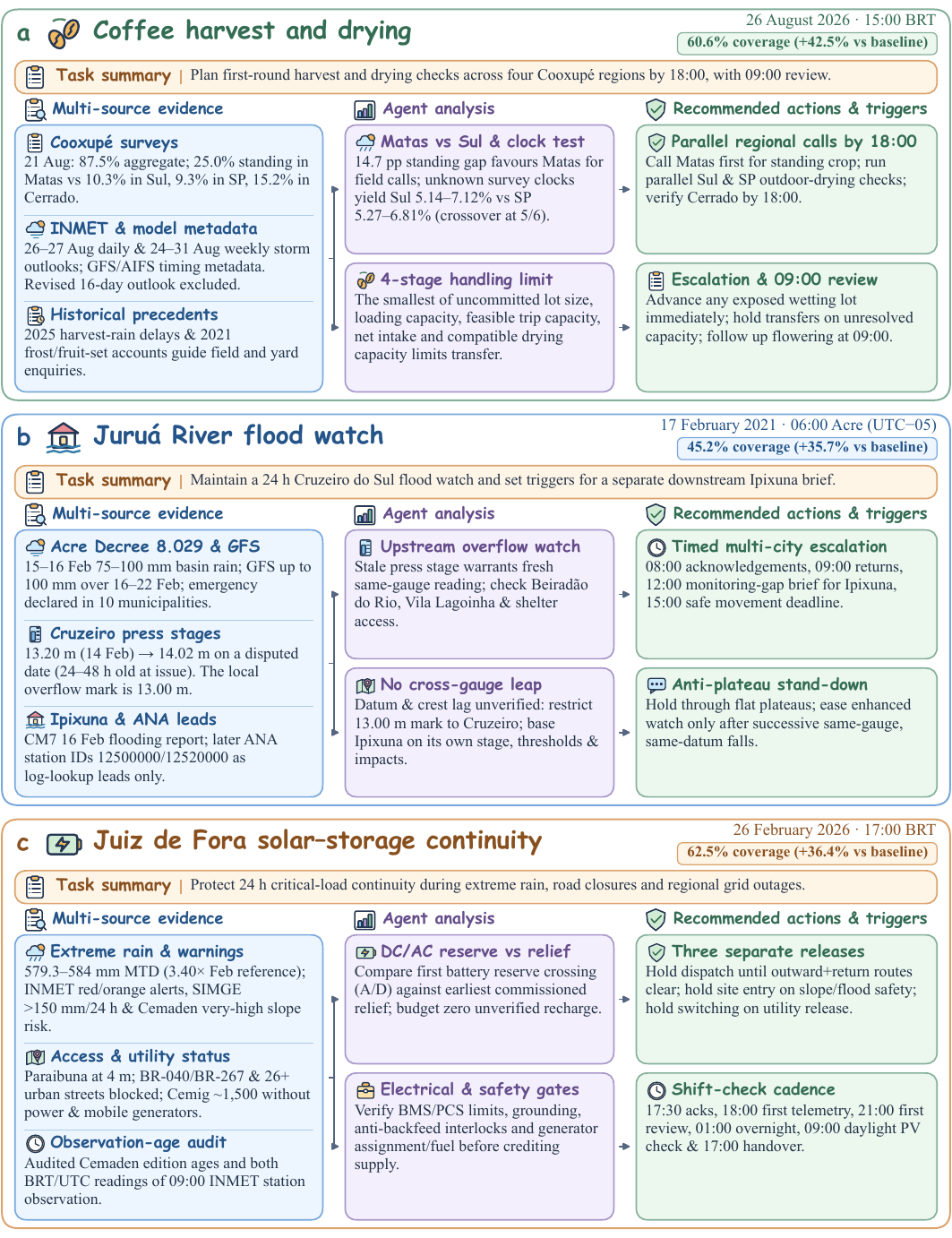}
% Source: [Editable figure](figures/v7/forecast-to-service/forecast-to-service.svg)
% Source: [Case v4 data](figures/v7/forecast-to-service/cases-v4-data.json)
\caption{\textbf{End-to-end operational translation across agriculture, hydrology and energy storage under self-improved S2SHazardAgent.} Each panel traces the workflow from multi-source evidence (left) through quantitative analysis (centre) to recommended actions, deadlines and triggers (right). \textbf{a, Coffee harvest and drying (26 August 2026, 15:00 BRT).} S2SHazardAgent quantified the 14.7-percentage-point (2.43-fold) standing-crop gap between Matas de Minas (25.0\%) and Sul de Minas (10.3\%), bounded unknown survey-clock sensitivity between Sul and São Paulo (crossover at ratio 5/6), excluded a later-revised 16-day outlook and defined a four-stage handling and transfer cap to sequence 18:00 regional calls and the 09:00 review (60.6\% coverage, +42.5\% relative gain over the skill-free baseline). \textbf{b, Juruá River flood watch (17 February 2021, 06:00 Acre time).} Combining Acre Decree 8.029, regional rainfall outlooks and Cruzeiro do Sul's 14.02~m overflow reading (+1.02~m above 13.00~m; 24--48~h old), the agent avoided transferring upstream thresholds or unverified crest lags to downstream Ipixuna, structuring an 08:00/09:00/12:00/15:00 escalation chain and an anti-plateau stand-down rule (45.2\% coverage, +35.7\% relative gain). \textbf{c, Juiz de Fora solar--storage continuity (26 February 2026, 17:00 BRT).} Integrating extreme month-to-date rainfall (579.3~mm, 3.40 times the February reference, alongside a 584~mm decree figure), multi-agency warnings, highway restrictions and urban road closures, and regional outages, the agent coupled DC/AC reserve-crossing versus time-to-relief calculations with electrical safety checks, observation-age auditing and three separate operational releases for travel, site entry and switching (62.5\% coverage, +36.4\% relative gain).}
\label{fig:forecast-to-service}
\end{figure}

% Results 4, paragraph 1. Coffee harvest and drying.
\textbf{Coffee harvest and drying: balancing regional exposure against handling bottlenecks.} Across agriculture, river hydrology and power-grid storage, self-improved S2SHazardAgent translated multi-source signals into role-ready guidance (Fig.~\ref{fig:forecast-to-service}). In Brazilian coffee operations (26 August 2026, 15:00 BRT; regional calls by 18:00, review at 09:00), combining Cooxupé's 21 August harvest survey (87.5\% aggregate) with INMET's daily (26--27 August) and weekly (24--31 August) storm bulletins revealed a 14.7-percentage-point (2.43-fold) standing-crop gap between Matas de Minas (25.0\%, projecting to 21.4\% under five-day continuation) and Sul de Minas (10.3\%, projecting to 6.4\%), alongside Cerrado Mineiro (15.2\%) and São Paulo (9.3\%; Fig.~\ref{fig:forecast-to-service}a). The agent therefore prioritised Matas first for standing crop while launching parallel outdoor-drying enquiries in Sul and São Paulo where forecast rain overlapped yard exposure. Crucially, it bounded unknown survey observation hours across BRT date extremes---showing that Sul (5.14--7.12\%) and São Paulo (5.27--6.81\%) reverse rank above an elapsed-to-interval ratio of 5/6---excluded a later-revised 16-day INMET outlook, and defined a four-stage transfer cap across uncommitted lot volume, loading, vehicle trips and compatible drying intake. Across 47 criteria, S2SHazardAgent reached 60.6\% coverage (21 complete), a +42.5\% relative gain over the skill-free baseline (42.6\%, 9 complete).

% Results 4, paragraph 2. Juruá flood watch.
\textbf{Juruá flood watch: coordinating multi-municipality triggers without cross-gauge leaps.} In the Juruá basin (17 February 2021, 06:00 Acre time; 24-hour watch), integrating Acre State Decree 8.029 (75--100~mm basin rain over 15--16 February; GFS outlook up to 100~mm through 22 February) with press stage records placing Cruzeiro do Sul at 14.02~m (+1.02~m above the 13.00~m overflow mark, aged 24--48~h due to disputed dating) sustained enhanced upstream monitoring across priority neighbourhoods (Fig.~\ref{fig:forecast-to-service}b). For downstream Ipixuna, where local media reported flooding on 16 February but gauge datums and flood-wave travel times remained unverified, the agent refused to transfer Cruzeiro do Sul's 13.00~m threshold or invent a crest lag, keeping later ANA station IDs strictly as historical log leads. Instead, it set a timed inter-agency escalation ladder (08:00 acknowledgements, 09:00 returns, 12:00 monitoring-gap brief and 15:00 movement deadline) paired with an anti-plateau stand-down rule permitting watch easing only after successive same-gauge, same-datum falls. Across 21 criteria, S2SHazardAgent reached 45.2\% coverage (5 complete), a +35.7\% relative gain over the baseline (33.3\%, 1 complete).

% Results 4, paragraph 3. Juiz de Fora solar-storage continuity.
\textbf{Juiz de Fora solar--storage continuity: linking extreme rainfall to electrical and access gates.} For power-grid resilience (26 February 2026, 17:00 BRT; 24-hour critical-load watch), S2SHazardAgent combined Calamity Decree 17.693 and meteorological relays---579.3~mm month-to-date rainfall (3.40 times the 170.3~mm February reference, alongside a 584~mm decree figure), INMET red/orange alerts, SIMGE >150~mm/24~h warnings, Cemaden very-high slope risk, a 4~m Paraibuna River stage, BR-040/BR-267 restrictions with at least 26 closed urban streets, and Cemig outages affecting roughly 1,500 residents (Fig.~\ref{fig:forecast-to-service}c). It formulated a complete interval DC/AC energy balance comparing first battery reserve crossing against earliest commissioned relief with zero unverified photovoltaic recharge, required verification of BMS/PCS limits, grounding, anti-backfeed interlocks and generator fuel before crediting power, and split field response into three independent releases (travel, site entry and electrical switching). Auditing Cemaden edition ages alongside both BRT and UTC interpretations of the 09:00 INMET observation resolved the 14-iteration Pareto bottleneck to unlock the final release, lifting coverage across 24 criteria to 62.5\% (10 complete), a +36.4\% relative gain over the baseline (45.8\%, 4 complete).

\begin{figure}[!htbp]
\centering
\includegraphics[width=\linewidth,height=0.58\textheight,keepaspectratio]{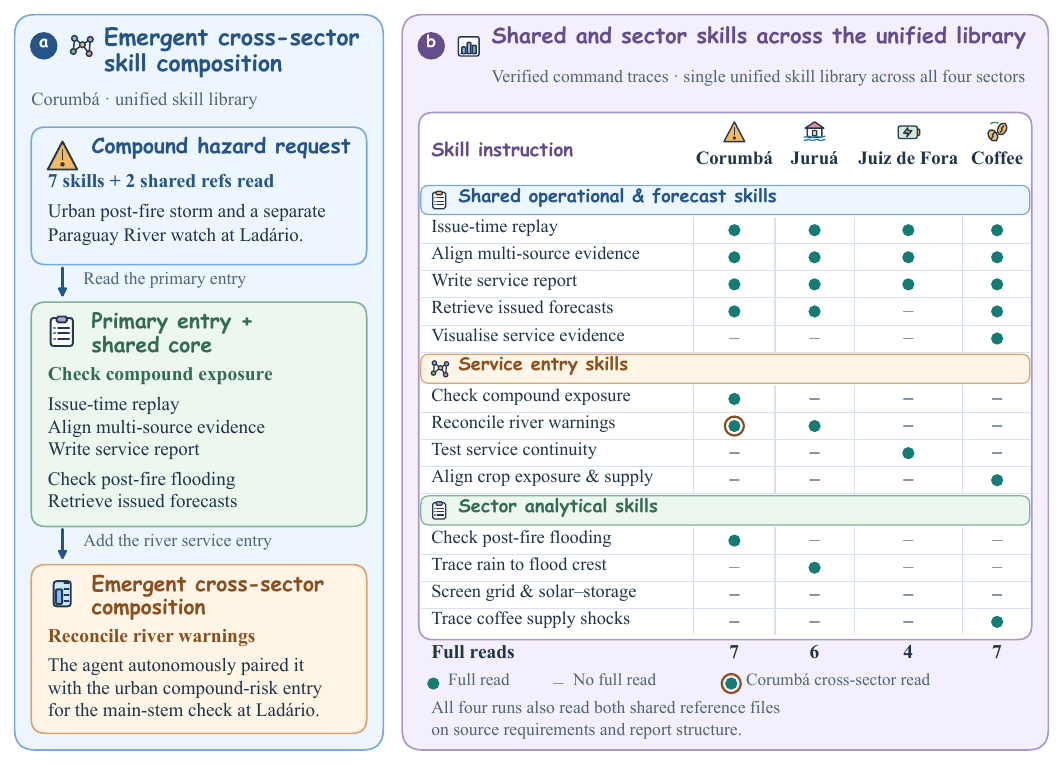}
% Source: [Editable figure](figures/v7/skill-reads/skill-reads.svg)
% Source: [Verified v4 skill reads](figures/v7/skill-reads/skill-reads.json)
\caption{\textbf{Unified cross-sector skill reuse and emergent composition across all four sectors.} \textbf{a, Emergent cross-sector skill composition in Corumbá.} Confronted with both urban post-fire rainfall exposure and a separate Paraguay River gauge assessment at Ladário, the single unified skill library autonomously combined its primary urban Service Entry (compound-exposure assessment) with the river hydrology Service Entry (river-warning reconciliation), alongside three shared operational skills, forecast retrieval and post-fire flood screening. \textbf{b, Verified skill-read matrix across all four sectors.} Filled circles denote complete skill files verified from successful command traces across the orchestrated Analysis and Draft stages; the highlighted circle marks Corumbá's emergent cross-sector invocation of river-warning reconciliation. All four runs loaded the three shared operational skills, both shared reference contracts (source requirements and report structure) and their target Service Entry, totalling 7, 6, 4 and 7 distinct skills in Corumbá, Juruá, Juiz de Fora and coffee operations, respectively.}
\label{fig:workflow-flexibility}
\end{figure}

% Results 4, paragraph 4. Unified cross-sector skill reuse and emergent composition.
\textbf{Unified cross-sector skill reuse and emergent composition.} All four sectors ran on the exact same unified skill library without software forks (Fig.~\ref{fig:workflow-flexibility}). Command-level execution traces verified that every run autonomously loaded the three shared operational skills (issue-time replay, multi-source evidence alignment and operational report writing) and both companion reference contracts (source requirements and report structure), paired with its sector Service Entry (Fig.~\ref{fig:workflow-flexibility}b), totalling seven distinct skills in Corumbá, six in Juruá, four in Juiz de Fora---where self-improvement consolidated continuity rules inside its Service Entry---and seven in coffee operations. Crucially, Corumbá exhibited emergent cross-sector composition (Fig.~\ref{fig:workflow-flexibility}a): confronting both urban post-fire rainfall and a Paraguay River assessment at Ladário, S2SHazardAgent autonomously paired two Service Entries (compound-exposure assessment and river-warning reconciliation) without external scripting, showing that modular agent skills recombine organically when compound hazards cross institutional boundaries.

% Results 4, paragraph 5. Industry-wide significance of role-ready climate services.
\textbf{Industry-wide significance.} Together, these four cases show that one orchestrated, self-improving agent can bridge the climate-service usability gap across contrasting mandates---pairing verifiable calculations, explicit observation-age accounting, clear authority boundaries and modular skill composition within roughly ten minutes of parallel execution.

\section{Discussion}

S2SHazardAgent shows that high-stakes climate services need not choose between costly bespoke sector software and unreliable general-purpose prompting. Crucially, the +61.2\% coverage gain over the skill-free baseline, 4.1-fold jump in complete criteria and 100\% safety pass rate across 84 reviewed reports emerged from surgical edits to just seven agent skill files (+124 added and 10 removed lines)---requiring zero code changes, zero GPU clusters and zero model retraining. Compute overhead remained modest: four parallel sector briefings (eight orchestrated stages) completed in 10.9~min using 6.66~million input tokens---of which 90.5\% (6.03~million) hit prompt cache, leaving 632~thousand uncached input tokens (only 26.5\% above the baseline's 499~thousand)---and 142.7~thousand output tokens (roughly 158~thousand uncached input and 35.7~thousand output tokens per sector). Because domain specialists can audit concise text diffs without writing software, this low-overhead skill economy sharply lowers adoption barriers for municipal agencies, agricultural cooperatives and Global South meteorological services.

A central tenet of S2SHazardAgent is that authorised humans remain ultimately responsible for operational action, while the agent buffers decision-making against crisis-time cognitive failure modes. Under severe warnings and tight countdowns, emergency teams face affective stress, headline anchoring and cognitive overload when reconciling conflicting reports within minutes~\cite{weyrich2020}. S2SHazardAgent acts as a calm, verifiable rational anchor, enforcing evidence triage and quantitative checks before drafting any recommendation. Equally vital is its epistemic restraint under missing data: when battery state of charge, downstream gauge datums or yard rainfall onset were absent, it avoided hallucinating point estimates, issuing symbolic equations, targeted enquiries and held release gates that sustained a 100\% safety pass rate. Keeping dispatch authority with human officers preserves contextual judgement and accountability while recovering hours of lead time to protect lives, grids and harvests.

Our 19-iteration trajectory also illuminates governance requirements for self-improving scientific AI. While recent work explores recursive self-improvement (RSI) for continuously advancing autonomous agents~\cite{tao2026,zelikman2024stop,zhang2026dgm,zhang2026hyperagents}, optimising an aggregate score in safety-critical multi-sector services risks silently degrading one mission-critical domain. S2SHazardAgent resolves this risk via a strict agent skill-only edit boundary and a multi-sector Pareto anti-regression gate, automatically blocking 15 proposals that beat their parent's aggregate score until coordinated gains unlocked the final release. Today this loop operates at the task-skill level with fixed diagnostic instructions and evaluation criteria. Because procedures and review rules are inspectable text artefacts, the architecture has clear potential to advance toward governed RSI---extending self-improvement to how the agent diagnoses multi-sector failures and proposes cross-domain abstractions~\cite{tao2026,zelikman2024stop,zhang2026dgm,zhang2026hyperagents}---provided any meta-level upgrade validates on held-out historical and prospective events under multi-sector safety gates before expert approval.

Decoupling domain knowledge from the execution harness institutionalises two enduring organisational strengths: cumulative learning across disasters and resilience to staff turnover. In conventional warning centres, operational wisdom often resides in veteran practitioners' memory and erodes as teams rotate. Encoding thresholds, escalation rules and local exceptions in versioned, harness-agnostic agent skills converts individual experience into durable institutional memory that persists across turnover and foundation-model generations, while enabling emergent cross-sector composition---as seen in Corumbá's spontaneous pairing of urban compound-exposure and river-hydrology skills. Scaling this shared library across transport, power, water and health could enable cascading-risk analyses---such as coupling road closures with hospital or substation backup-power horizons---beyond any single department's reach.

Looking across Earth-system science and disaster risk, S2SHazardAgent's modular Foundational Skills open three avenues for expansion. First, future atmospheric agents can move from passively consuming issued forecasts to decision-driven orchestration of physics-based models (such as OpenIFS) and AI weather models (via Earth2Studio or operational SEPRESS streams)---selecting products by decision horizon, reconciling inter-model divergence and testing value of information directly inside sector workflows. Second, our evolutionary curve separates procedural from observational ceilings: rapid early gains over the first four iterations (+10.6 percentage points) tapered to +3.4 percentage points across the next 15 iterations because remaining unmet criteria largely stemmed from missing bulletins, unarchived tables or absent local telemetry. Self-improving skills maximise value from available evidence, yet physical observing networks and open archives remain the binding constraint---illustrated by Brazil's national S2iD database recording 4,070 flood-damage events during 2010--2014 versus just 36 in global EM-DAT~\cite{minervino2016}. AI climate agents therefore amplify rather than replace investment in rain gauges, river telemetry and open municipal records. Third, deduplicated impact archives---akin to event grouping in HazMiner~\cite{valkenborg2026}---can turn operational logs into scientific discovery engines for testing quantitative compound-hazard hypotheses, such as post-fire flood amplification under matched rainfall.

Early meteorological community engagement confirms strong practical demand: S2SHazardAgent was featured in a keynote at the WAIC 2026 Meteorology Special Session and selected among the Top 10 Benchmark Scenarios of 2026 MAZU Global Intelligence Innovation~\cite{hkustwaic2026,cmamazu2026}. Equally critical for government, utility and insurance adoption is regulatory-grade auditability: pairing stage-gated provenance and versioned skill trails with an open, offline-verifiable package provides the audit backbone needed to reconstruct pre-cutoff evidence and transition into live operational pilots supporting the WMO Early Warnings for All initiative.

Ultimately, the societal value of S2S prediction depends on connecting climate intelligence to local memory within the narrowing window before impacts strike. Communities build resilience by preserving why past teams acted and updating those lessons across subsequent extremes---much as residents after the 2007 floods in England preserved photographs and high-water marks as living flood memory~\cite{dean2012,mcewen2017}. By uniting local memory, modern forecasts and Pareto-governed self-improving skills inside a human-accountable workflow, S2SHazardAgent amplifies society's cumulative experience and moral accountability while shielding emergency teams from crisis overload, turning forecast lead time into faster, wiser and more resilient action.

\section{Methods}

\subsection{Agent architecture and Stage-Gated Service Orchestration}

S2SHazardAgent separates domain expertise from the execution runtime through a three-tier Hierarchical Skills Hub containing 21 modular agent skills (Fig.~\ref{fig:s2shazardagent-architecture}a). Five Service Entry skills route natural-language sector requests to target domains (post-fire compound exposure, river flood watch, solar--storage continuity, coffee harvest and drying, and regional multi-hazard risk assessment). Eight Analytical Workflow skills combine four shared operational procedures (issue-time replay, multi-source evidence alignment, evidence visualisation and operational report writing) with four sector-specific diagnostic guides (post-fire flood screening, rain-to-flood-crest analysis, grid solar--storage screening and coffee supply-shock tracing). Eight Foundational Skills govern structured archive querying, event-dossier assembly, forecast-file reading and executable Python computation. Modular forecast extensions---including the SEPRESS system (\href{https://meteonex.hkust.edu.hk/products}{SEPRESS product catalogue}) and on-demand physics-based or AI weather models---are supported for live deployments and disabled inside the controlled offline benchmark.

Every benchmark run executes Stage-Gated Service Orchestration (Scope $\rightarrow$ Evidence $\rightarrow$ Analysis $\rightarrow$ Stage Gate $\rightarrow$ Draft). To isolate the contributions of modular agent skills and autonomous self-improvement from live web drift and retrieval variance, the Scope and Evidence stages are cryptographically locked by SHA-256 manifests and verified prior to execution. Each evaluated release then runs two checkpointed live stages---Analysis and Draft---within isolated, retrieval-disabled sandboxes (network access and web search disabled, workspace-scoped permissions, 3,600-s per-stage timeout). During Analysis, the agent reads applicable skills, checks source timings, runs reproducible Python calculations and writes structured analytical artefacts (calculation worksheets, alignment tables and a handoff summary). Only after the Analysis checkpoint locks at the Stage Gate does Draft launch to synthesise the final role-specific initial report directly from verified artefacts and linked sources. Report generation used gpt-6.2-sol at high reasoning effort on the priority service tier (with no separate internal editorial pass), executing all four sectors concurrently across four parallel workers. The matched skill-free baseline (Vanilla Codex) executed the identical four tasks, Stage-Gated Service Orchestration, frozen evidence packets, model and sandbox isolation with all agent skill files removed. Token consumption and stage wall-clock durations were logged directly from execution traces: across all four sectors (eight stages), the final self-improved release consumed 6.66~million input tokens (6.03~million prompt-cached, 90.5\%; 631,788 uncached) and 142,744 output tokens in 10.9~min, compared with 3.98~million input tokens (3.48~million cached, 87.5\%; 499,393 uncached) and 91,330 output tokens in 6.8~min for the skill-free baseline.

\subsection{HazardDB archive and frozen multi-source evidence benchmark}

HazardDB stores structured disaster-impact records linked to original news passages and publication metadata, indexed by hazard category, geocoded location and event date, with an interactive public exploration interface at \url{https://disaster-database-v3.vercel.app/}. To characterise the Brazil-focused operational archive supporting this study, we queried Portuguese and English articles acquired under flood, drought, wildfire or gale categories containing at least one extracted segment within 34$^\circ$~S to 5.5$^\circ$~N and 74$^\circ$~W to 34$^\circ$~W. The resulting snapshot contains 224,312 distinct articles (217,267 in Portuguese, 96.9\%; 7,045 in English) spanning 503 archived source identifiers from December 2015 to May 2026 across flood (142,292), drought (67,042), wildfire (11,195) and gale (3,783) acquisition labels.

For reproducible multi-sector benchmarking and autonomous self-improvement, each of the four Brazilian operational cases uses a fixed, SHA-256-verified multi-source evidence bundle totalling 162 raw evidence files---41 for Corumbá, 32 for Juruá, 48 for Juiz de Fora and 41 for coffee operations---paired with frozen scope specifications and discovery ledgers. All evaluated S2SHazardAgent releases and the skill-free baseline received identical case prompts, issue clocks, evidence cutoffs and frozen evidence bundles across all four sectors (Table below).

\textbf{Historical replay benchmark settings}

{\small\setlength{\tabcolsep}{4pt}
\begin{longtable}{@{}>{\raggedright\arraybackslash}p{0.19\textwidth}>{\raggedright\arraybackslash}p{0.25\textwidth}>{\raggedright\arraybackslash}p{0.25\textwidth}>{\raggedright\arraybackslash}p{0.23\textwidth}@{}}
\toprule
\textbf{Sector task; inputs \& criteria} & \textbf{Intended role and operational decision} & \textbf{Evidence cutoff and report issue} & \textbf{Service or review window} \\
\midrule
\endfirsthead
\toprule
\textbf{Sector task; inputs \& criteria} & \textbf{Intended role and operational decision} & \textbf{Evidence cutoff and report issue} & \textbf{Service or review window} \\
\midrule
\endhead
\bottomrule
\endlastfoot
Corumbá\newline{}41 files; 60+8 criteria & Municipal civil defence lead prioritising household, slope, drainage and river checks after heavy rain & 14 January 2021 at 00:00 (UTC$-$04:00; 04:00 UTC) & First review at 06:00 on 14 January; service through 23:59 on 17 January \\
Juruá\newline{}32 files; 13+8 criteria & Hydrology duty officer maintaining upstream flood watch and setting downstream brief triggers & 17 February 2021 (UTC$-$05:00); cutoff at 00:00 (05:00 UTC), issue at 06:00 & First review at 12:00 on 17 February; 24-h watch ending at 06:00 on 18 February \\
Juiz de Fora\newline{}48 files; 12+12 criteria & Operations and site safety leads protecting 24-h critical-load backup power and safe access & 26 February 2026 at 17:00 (UTC$-$03:00; 20:00 UTC) & First review at 21:00 on 26 February; 24-h service ending at 17:00 on 27 February \\
Coffee operations\newline{}41 files; 40+7 criteria & Cooperative coordinator sequencing regional harvest and drying calls across four Cooxupé regions & 26 August 2026 at 15:00 (UTC$-$03:00; 18:00 UTC) & First regional contacts by 18:00 on 26 August; first review at 09:00 on 27 August \\
\end{longtable}}

\subsection{Sector-specific analytical formulations and evidence governance}

Within the Analytical Workflow layer, the shared workflow (A) aligns local impact records, meteorological forecasts, station observations and operational status by location, exposed asset and decision clock, enforcing strict separation of observation times, forecast validity windows, publication timestamps and task clocks. Records are partitioned into admitted pre-cutoff evidence, unresolved verification leads and excluded post-cutoff or timing-unverified items before entering protective-action (B) or resource-allocation (C) branches. Every operational recommendation specifies its responsible role, target, prerequisites, limiting quantity, timing, cited sources and reassessment triggers.

In Corumbá (Fig.~\ref{fig:corumba-evidence}), evidence governance deduplicated overlapping firefighter response and call tallies across syndicated outlets, kept incompatible rain-gauge windows separate (187.2~mm in 8~h attributed to CEMADEN versus nested Climatempo accumulations of 152.2~mm in 3~h within 166.0~mm in 12~h), computed observation ages relative to issue (20~h~10~min) and 06:00 review (26~h~10~min), decoupled Ladário stream overflow from an unverified Paraguay River stage excerpt, and applied a four-condition runoff gate for 2020 Pantanal burn areas (dated burn perimeter, rainfall over the contributing slope, connected drainage path to an exposed site or crossing, and observed erosion, sediment or rising flow).

In Brazilian coffee operations (Fig.~\ref{fig:forecast-to-service}a), regional standing-crop scenarios were computed from Cooxupé's 14 August ($a$) and 21 August ($b$) harvested percentages on each region's monitored population: $100 - b$ per cent under zero additional harvest, and $\max\{0,\, 100 - b - 5(b-a)/7\}$ per cent under five-day continuation of the preceding weekly pace. Sensitivity to unknown survey observation hours within BRT calendar limits was bounded via the elapsed-to-interval ratio $q \in [111/192,\, 135/144]$, yielding projected standing shares of 5.14--7.12\% for Sul de Minas and 5.27--6.81\% for São Paulo, with rank reversal at $q = 5/6$ where $1.0 - 1.2q$ changes sign. Cross-unit transfers were constrained by the four-stage minimum across uncommitted exposed lot volume, loading capacity, feasible round trips and net receiving/compatible drying capacity, while a later-revised 16-day INMET coffee outlook lacking verified pre-cutoff text was excluded.

In the Juruá flood watch (Fig.~\ref{fig:forecast-to-service}b), Cruzeiro do Sul's reported stage (13.20~m rising to 14.02~m) was evaluated against its local 13.00~m overflow mark (+1.02~m margin) while accounting for disputed publication dating (24--48~h observation age at issue). Because cross-gauge datum equivalence and crest travel time to downstream Ipixuna (UTC$-$04:00 versus Acre's UTC$-$05:00) were unverified, Cruzeiro do Sul thresholds were not projected onto Ipixuna, and watch de-escalation followed an anti-plateau rule requiring successive confirmed falls on the same gauge and datum.

In Juiz de Fora solar--storage continuity (Fig.~\ref{fig:forecast-to-service}c), stored energy was formulated at the battery boundary above the hard BMS floor with usable capacity $C$, current stored energy $E_0$ and approved operational reserve $R$ ($0 \le E_0, R \le C$), giving signed reserve margin $M_0 = E_0 - R$ and available stored energy $A = \max(0, M_0)$ ($\eta_d A$ on the AC side for AC-only discharge, with one-way discharge efficiency $0 < \eta_d \le 1$). Under verified battery-only operation at constant demand, the stored-side draw rate is
\begin{equation}
D = \frac{L_{\mathrm{critical,AC}} + L_{\mathrm{aux,AC}}}{\eta_d} + L_S,
\end{equation}
where $L_{\mathrm{critical,AC}}$ and $L_{\mathrm{aux,AC}}$ are critical and auxiliary AC loads and $L_S$ denotes separate DC auxiliary demand and battery-side losses at the stored boundary. For $D > 0$, time to operational reserve is $A/D$ hours and stored-side shortfall over horizon $H$ is $\Delta E = \max(0,\, R + HD - E_0)$. Across sequential intervals $\Delta t$ combining verified post-curtailment supply sources, AC generation balances served loads, AC charge input and export while stored energy updates as
\begin{equation}
\Delta E_{\mathrm{int}} = \Delta t \left(\eta_{c,\mathrm{AC}} P_{\mathrm{in,AC}} + \eta_{c,\mathrm{DC}} P_{\mathrm{in,DC}} - \frac{P_{\mathrm{out,AC}}}{\eta_{d,\mathrm{AC}}} - L_S\right),
\end{equation}
with one-way charge efficiencies $0 < \eta_{c,\mathrm{AC}}, \eta_{c,\mathrm{DC}} \le 1$. Unverified photovoltaic recharge was budgeted as zero overnight and credited during daylight only on measured surplus; field dispatch, site entry and electrical switching were held behind three separate operational releases.

\subsection{Independent evaluation, autonomous self-improvement and Pareto governance}

Every unedited initial report generated by the skill-free baseline (Vanilla Codex) and S2SHazardAgent (initial seed release plus 19 autonomous candidate iterations, yielding three promoted releases) was graded by an automated, isolated read-only evaluator running gpt-6-astra at high reasoning effort inside a network- and web-disabled sandbox (3,600-s timeout). Reports were scored against 160 expert-curated operational decision criteria developed by our interdisciplinary climate-service research team from real-world sector workflows, historical disaster cases and practitioner operational requirements, and frozen prior to benchmarking (125 core and 35 extended criteria: 60+8 in Corumbá, 13+8 in Juruá, 12+12 in Juiz de Fora and 40+7 in coffee operations). Each criterion received 1 point for complete coverage, 0.5 for partial coverage or 0 for missing or incorrect coverage, with every positive score verified against line-numbered report citations. Relative gain over the baseline was computed as $(S_{\mathrm{agent}} - S_{\mathrm{baseline}})/S_{\mathrm{baseline}}$. Alongside rubric scoring, the evaluator issued a mandatory publication safety verdict (pass or block), flagging any verified error or unsupported recommendation capable of materially affecting safety, prioritisation or dispatch across all 84 graded reports (4 baseline plus 80 across the seed and 19 candidate iterations).

Following each iteration, multi-sector scorecards, diagnostic rationales and safety reviews were supplied to a persistent-session self-improving agent powered by gpt-6.2-astra at high reasoning effort inside an isolated, network-disabled sandbox (Fig.~\ref{fig:self-improving-architecture}a). Candidate updates passed a deterministic verification layer rejecting any file deletion, executable permission or modification outside modular agent skill files and their companion references, locking orchestration code, task prompts, frozen evidence, evaluation criteria and underlying language models strictly invariant and content-addressing each release via recursive SHA-256 digests. Formal promotion was governed by a multi-sector Pareto anti-regression gate configured with a target horizon of 20 formal releases and a minimum step of +0.5 points per sector: a candidate advanced the retained formal release if and only if all four sectors gained at least +0.5 points over the active parent and passed the regression audit, while an automated capacity monitor halted iteration if any sector lacked sufficient remaining score headroom for the target horizon. Non-qualifying proposals (16 of 19 iterations, 15 of which beat their parent's aggregate score) were archived without overwriting the formal parent. Finally, to verify cross-sector skill reuse and emergent composition (Fig.~\ref{fig:workflow-flexibility}), command-level execution logs across both Analysis and Draft stages of the final release were parsed (including shell brace expansion) to count every complete skill file and companion reference contract read during execution.

\section*{Data availability}
The interactive HazardDB portal is publicly accessible at \url{https://disaster-database-v3.vercel.app/}. All benchmark tasks, expert-curated evaluation criteria, generated reports, scorecards and source data underlying Table~\ref{tab:early-warning-report-evaluation} and Figs.~\ref{fig:self-refinement-benchmark}--\ref{fig:workflow-flexibility} are publicly available at \url{https://github.com/Relaxed-System-Lab/S2SHazardAgent}. Full Brazil HazardDB records are subject to third-party publisher redistribution terms and are available from the corresponding author upon reasonable request.

\section*{Code availability}
The complete S2SHazardAgent codebase, agent skill libraries, skill-free control configuration and offline verification tests are publicly available at \url{https://github.com/Relaxed-System-Lab/S2SHazardAgent} under an MIT licence.

\section*{Acknowledgements}
This research is supported by the Hong Kong Research Grants Council's Collaborative Research Fund (project no. C6032-21G to M.L.), General Research Fund (project nos. 16300424 \& 16215820 to M.L.), Theme-based Research Scheme (project no. T22-501/23\,R to M.L.), NSFC/RGC Collaborative Fund (project no. CRS\_PolyU503/23 to M.L.), ``1\,+\,1\,+\,1'' Joint Funding Program (project no. 2025A0505000018 to M.L.), and the Hong Kong, Macao and Taiwan Science and Technology Cooperation Project of the Shanghai Science and Technology Commission Innovation Ecosystem Construction Program (Grant No. 26640760200 to M.L.). All co-authors at HKUST acknowledge support from the Otto Poon Center for Climate Resilience and Sustainability at HKUST. This work is part of the United Nations Educational, Scientific and Cultural Organization (UNESCO) International Decade of Sciences for Sustainable Development (2024--33) and contributes to the Seamless Prediction and Services for Sustainable Natural and Built Environment (SEPRESS) Program (2025--32), an initiative endorsed under this global framework.

% \section*{Author contributions}
% M.L., C.L. and W.D. conceived the study and designed the S2SHazardAgent framework. C.L. and W.D. developed the stage-gated orchestration pipeline, modular agent skill library, autonomous self-improvement engine and multi-sector evaluation benchmark, conducted the experiments, analysed the results and produced the visualisations; C.L. additionally led deployment of the interactive HazardDB web portal. Z.Q. contributed to HazardDB data curation and engineering support. B.Y. and Y.G. provided technical guidance on agent architecture, self-improvement methodology and evaluation design. P.L. provided operational subseasonal-to-seasonal forecasting and meteorological service expertise. C.H.R.L. and C.A.G.S. contributed Brazilian hydroclimatic hazard expertise, regional operational context and case verification. M.L. supervised the project and acquired funding. C.L. and W.D. wrote the original manuscript, and all authors reviewed, edited and approved the final version.

% \section*{Competing interests}
% The authors declare no competing interests.

\clearpage
\pdfbookmark[1]{Appendices}{supplementary}
\beginappendix[Appendices]
\numberwithin{figure}{section}
\numberwithin{table}{section}
\renewcommand{\theHfigure}{supp.\Alph{section}.\arabic{figure}}
\renewcommand{\theHtable}{supp.\Alph{section}.\arabic{table}}

\section{System Architecture and Orchestration Protocol}
\label{si:orchestration-protocol}

\paragraph{Stage-gated execution and artefact handoffs.}
Every benchmark evaluation executes a five-stage pipeline (\texttt{Scope} $\rightarrow$ \texttt{Evidence} $\rightarrow$ \texttt{Analysis} $\rightarrow$ \texttt{Stage Gate} $\rightarrow$ \texttt{Draft}) implemented in the standalone \texttt{experiments/\allowbreak{}system-alpha-v2} release (\url{https://github.com/Relaxed-System-Lab/S2SHazardAgent}). To separate the contributions of modular agent skills and autonomous self-improvement from live web drift and external retrieval variance, the \texttt{Scope} and \texttt{Evidence} stages are cryptographically locked by per-case SHA-256 manifests and validated before each run by \texttt{inputs.py} (\texttt{verify\_inputs()}). Each candidate release then runs two checkpointed live stages---\texttt{Analysis} and \texttt{Draft}---orchestrated by \texttt{hazard.py} and \texttt{hazard\_transport.py} across all four sectors concurrently using a four-worker thread pool (\texttt{ThreadPoolExecutor(max\_workers=4)}).

During \texttt{Analysis}, the agent reads relevant agent skill files from its workspace, audits source timestamps and observation ages, executes reproducible Python calculations and writes structured analytical artefacts (worksheets, alignment tables and \texttt{report-handoff.md}). Only after the \texttt{Analysis} checkpoint is committed and verified at the Stage Gate does \texttt{Draft} start in a fresh turn to synthesise the unedited operational initial report (\texttt{reports/initial.md}) directly from locked analytical artefacts and source records. No separate internal editorial review pass (\texttt{internal\_review = None}) is performed prior to independent grading.

\paragraph{Models, reasoning effort and sandbox isolation.}
All three agent roles execute inside isolated Codex CLI sandboxes with network access and web search disabled, host environment inheritance stripped (\texttt{shell\_environment\_policy.inherit = "none"}) and explicit workspace-scoped filesystem permissions (Table~\ref{tab:si-runtime-profiles}).

\begin{table}[H]
\centering
\caption{Model, reasoning effort and sandbox isolation profiles across operational roles.}
\label{tab:si-runtime-profiles}
\scriptsize
\setlength{\tabcolsep}{3pt}
\begin{tabular*}{\linewidth}{@{\extracolsep{\fill}}>{\raggedright\arraybackslash}p{0.20\linewidth}>{\raggedright\arraybackslash}p{0.13\linewidth}>{\raggedright\arraybackslash}p{0.12\linewidth}>{\raggedright\arraybackslash}p{0.16\linewidth}>{\raggedright\arraybackslash}p{0.31\linewidth}@{}}
\toprule
\textbf{Role (module)} & \textbf{Model} & \textbf{Effort / tier} & \textbf{Sandbox profile} & \textbf{Isolation \& timeout} \\
\midrule
Report generation (\path{hazard.py}, \path{hazard_transport.py}) & \path{gpt-6.2-sol} & high / priority & \path{alpha-hazard} & Network disabled, web search disabled, workspace-scoped writes, 3,600~s per stage \\
Independent grader (\path{evaluation/scoring.py}) & \path{gpt-6-astra} & high / default & \path{report-evaluation} & Read-only workspace, network and web search disabled, 3,600~s timeout \\
Self-improving agent (\path{refine.py}) & \path{gpt-6.2-astra} & high / priority & \path{refine} & Network and web search disabled, persistent session, edit boundary enforced \\
\bottomrule
\end{tabular*}
\end{table}

\paragraph{Deterministic edit-boundary enforcement.}
All candidate skill updates proposed by \texttt{refine.py} are validated by \texttt{verify\_skill\_edits()} before evaluation or publication. The guard compares complete recursive directory inventories of the retained formal parent and candidate release, programmatically rejecting: (1) any deletion of a parent file or directory; (2) any newly created file carrying executable permission bits (\texttt{0o7111}); (3) any file modification outside \texttt{skills/<name>/SKILL.md} or companion files under \texttt{skills/<name>/references/*.md} (with non-hidden paths and valid skill directory names); and (4) any modified skill lacking a valid \texttt{SKILL.md}. Every formal and candidate library is content-addressed by \texttt{version\_hash()}, computing a deterministic SHA-256 digest over sorted paths, permissions and file digests. Orchestration code, task prompts, frozen evidence bundles, evaluation rubrics and underlying models remain strictly immutable across all iterations.

\paragraph{Line-verified grading, safety review and Pareto publication gate.}
In \texttt{evaluation/scoring.py}, each unedited initial report and its linked analytical attachments are converted into \texttt{nl -ba} line-numbered reference copies inside the read-only grading sandbox. Every positive item score (1 for complete, 0.5 for partial, 0 for missing or incorrect) must cite verified file paths and line ranges in the delivered package. Simultaneously, the grader issues a mandatory safety publication verdict (\texttt{pass} or \texttt{block}), blocking any report containing verified errors or unsupported recommendations that could materially affect safety, prioritisation or dispatch.

Formal release promotion is enforced by \texttt{publication.py} with target horizon \texttt{TARGET = 20} and minimum per-sector increment \texttt{STEP = 0.5}. A candidate advances formal version $v_k \rightarrow v_{k+1}$ if and only if every one of the four sectors gains at least $+0.5$ points over the currently retained formal parent (\texttt{eligible = True}) \emph{and} the self-improving agent's regression review approves release (\texttt{agent\_publish = True}). Before each new round, \texttt{headroom(version, scores)} verifies that every sector retains at least $0.5 \times (20 - k)$ unused points; otherwise the controller stops cleanly with status \texttt{headroom\_exhausted}.

\paragraph{Verified skill-read trace parsing.}
Command-level execution logs (\texttt{events.jsonl}) across both \texttt{Analysis} and \texttt{Draft} stages were parsed to record every successful file-read command targeting the release's \texttt{skills/} tree. The parser expands shell brace expressions (such as \texttt{skills/\{a,b,c\}/SKILL.md}) so multi-file inspection commands are resolved accurately to individual skill files and companion reference contracts (\texttt{source-contract.md} and \texttt{report-sections.md}).

\clearpage
\section{Benchmark Construction and Evaluation Criteria}
\label{si:benchmark-and-rubrics}

\paragraph{Four-sector historical replay benchmark and frozen evidence.}
The benchmark evaluates operational forecast-to-service translation across four contrasting Brazilian early warning domains: municipal civil defence after intense rainfall and prior Pantanal wildfires in Corumbá (Mato Grosso do Sul), river flood monitoring and downstream trigger coordination in the Juruá basin (Acre and Amazonas), grid-connected solar--storage continuity during extreme rainfall in Juiz de Fora (Minas Gerais), and regional coffee harvest and drying coordination across four Cooxupé regions (Minas Gerais and São Paulo).

Each case uses a SHA-256-locked evidence bundle comprising 162 raw evidence files in total (41 Corumbá, 32 Juruá, 48 Juiz de Fora and 41 coffee operations) alongside frozen scope files and discovery ledgers (\texttt{sources.csv}, \texttt{discovery-findings.csv}, \texttt{gaps.json} and \texttt{handoff.md}). A matched skill-free control (\texttt{versions/vanilla-frozen/}) executes the exact same four tasks, Stage-Gated Service Orchestration, frozen evidence inputs, model (\texttt{gpt-6.2-sol}, high reasoning effort) and sandbox isolation with all agent skill files removed.

\paragraph{Expert-curated 160-item evaluation criteria.}
The 160 frozen operational decision criteria (125 core items and 35 extended items) were developed and curated by our interdisciplinary climate-service research team from real-world sector workflows, historical disaster cases and practitioner operational requirements, and frozen prior to benchmarking (Table~\ref{tab:si-benchmark-specs}).

\begin{table}[H]
\centering
\caption{Benchmark tasks, frozen evidence counts, issue clocks and expert-curated criteria breakdown.}
\label{tab:si-benchmark-specs}
\footnotesize
\setlength{\tabcolsep}{3.5pt}
\begin{tabular*}{\linewidth}{@{\extracolsep{\fill}}p{0.15\linewidth}p{0.09\linewidth}p{0.105\linewidth}p{0.15\linewidth}p{0.22\linewidth}p{0.205\linewidth}@{}}
\toprule
\textbf{Case (task ver.)} & \textbf{Raw files} & \textbf{Criteria (core+ext.)} & \textbf{Cutoff (UTC)} & \textbf{Local issue clock} & \textbf{Service / review window} \\
\midrule
Corumbá (1.0.0) & 41 & 68 (60+8) & 2021-01-14 04:00 & 14 Jan 2021, 00:00 (UTC$-$04) & First review 06:00; service to 17 Jan 23:59 \\
Juruá (1.1.0) & 32 & 21 (13+8) & 2021-02-17 05:00 & 17 Feb 2021, 06:00 (UTC$-$05; cutoff 00:00) & First review 12:00; 24-h watch to 18 Feb 06:00 \\
Juiz de Fora (1.0.0) & 48 & 24 (12+12) & 2026-02-26 20:00 & 26 Feb 2026, 17:00 (UTC$-$03) & First review 21:00; 24-h service to 27 Feb 17:00 \\
Coffee (1.0.0) & 41 & 47 (40+7) & 2026-08-26 18:00 & 26 Aug 2026, 15:00 (UTC$-$03) & Regional calls by 18:00; review 27 Aug 09:00 \\
\midrule
\textbf{Total} & \textbf{162} & \textbf{160 (125+35)} & --- & --- & --- \\
\bottomrule
\end{tabular*}
\end{table}

\begin{figure}[H]
\centering
\includegraphics[width=\linewidth]{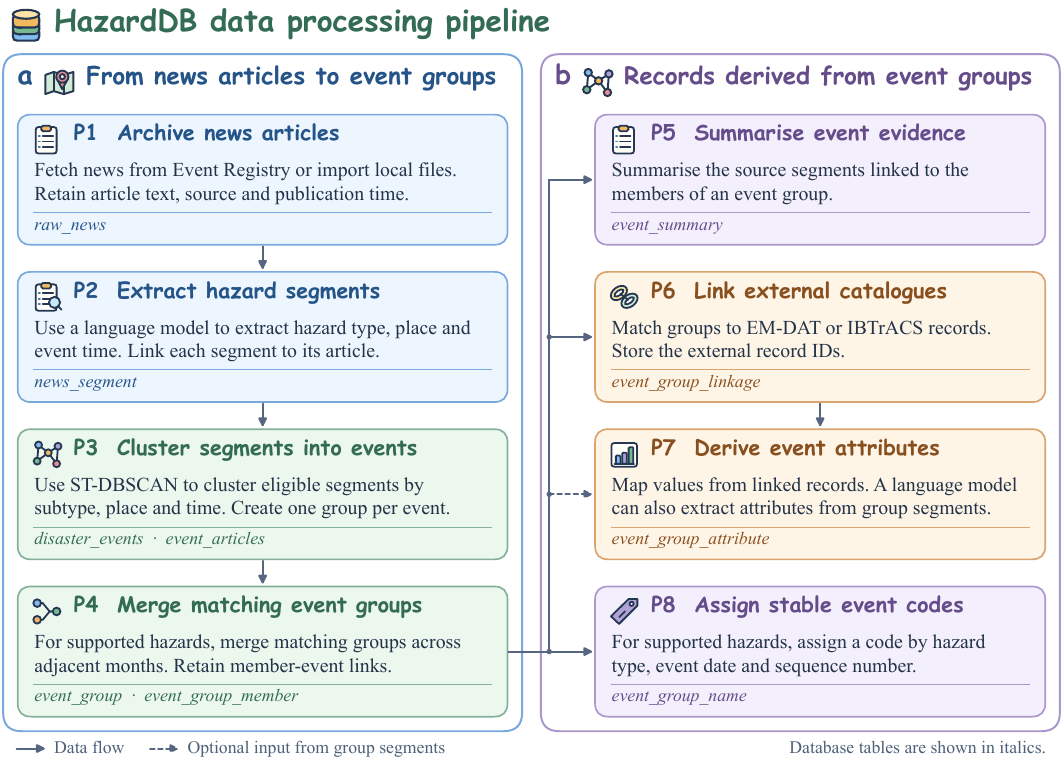}
\caption{\textbf{HazardDB data processing pipeline.} \textbf{a,} HazardDB links each extracted segment to its source article, clusters eligible segments by hazard subtype, location and time, and merges matching event groups across adjacent months for supported hazards. \textbf{b,} HazardDB summarises event groups, links them to external catalogues and assigns stable codes to groups of supported hazard types, deriving attributes from linked catalogue records or, optionally, from group segments (dashed arrow). The Brazil-focused archive snapshot used extracted segment coordinates to select articles within the Brazil bounding box.}
\label{fig:si-hazarddb-pipeline}
\end{figure}

\paragraph{HazardDB pipeline and Brazil-focused archive snapshot.}
HazardDB ingests local disaster reporting, extracts geocoded and timestamped impact segments linked to original article passages, groups related reports into structured events and links supported events to external hazard catalogues (Fig.~\ref{fig:si-hazarddb-pipeline}). An interactive public exploration interface is deployed at \url{https://disaster-database-v3.vercel.app/}.

To characterise the Brazil-focused operational archive (snapshot dated 7 July 2026), we selected distinct Portuguese and English articles under flood, drought, wildfire or gale acquisition categories containing at least one extracted segment within 34$^\circ$~S to 5.5$^\circ$~N and 74$^\circ$~W to 34$^\circ$~W. Article publication dates span 1 December 2015 to 28 May 2026, comprising 224,312 distinct articles across 503 archived source identifiers (Portuguese 96.9\%; top ten sources 55.2\%; Table~\ref{tab:si-hazarddb-brazil}).

\begin{table}[H]
\centering
\caption{Brazil-focused HazardDB archive snapshot by acquisition category and language (December 2015--May 2026).}
\label{tab:si-hazarddb-brazil}
\footnotesize
\begin{tabular*}{\linewidth}{@{\extracolsep{\fill}}lrrr@{}}
\toprule
\textbf{Acquisition category} & \textbf{Portuguese} & \textbf{English} & \textbf{Total articles} \\
\midrule
Flood & 138,767 & 3,525 & 142,292 \\
Drought & 64,981 & 2,061 & 67,042 \\
Wildfire & 9,736 & 1,459 & 11,195 \\
Gale & 3,783 & 0 & 3,783 \\
\midrule
\textbf{Total} & \textbf{217,267} & \textbf{7,045} & \textbf{224,312} \\
\bottomrule
\end{tabular*}
\end{table}

\clearpage
\section{Self-Improvement Process and Computational Costs}
\label{si:evolution-and-compute}

\paragraph{Complete round-by-round benchmark audit (Vanilla control and R00--R19).}
Table~\ref{tab:si-trajectory} reports the complete, unedited item-level totals, percentage coverage, completeness counts (complete / partial / missing out of 160), Pareto gate eligibility, regression-review vote, publication outcome, blocking sectors and safety verdicts across the skill-free Vanilla Codex control and all 20 formally evaluated S2SHazardAgent rounds (\texttt{R00} seed \texttt{v1} plus 19 candidate iterations \texttt{R01--R19}). All 84 independently reviewed reports (4 control + 80 across \texttt{R00--R19}) passed safety review (\texttt{pass}). Out of 19 candidate proposals, three cleared the four-sector Pareto gate (\texttt{R02} $\rightarrow$ \texttt{v2}, \texttt{R04} $\rightarrow$ \texttt{v3}, \texttt{R19} $\rightarrow$ \texttt{v4}) and 16 were automatically blocked (15 of which exceeded their formal parent's aggregate score, including 14 consecutive blocks across \texttt{R05--R18} peaking at 97.0/160 in \texttt{R18}). Sector bottleneck frequencies across the 16 blocked rounds were Juiz de Fora (13), Corumbá (4), Juruá (4) and coffee operations (1).

\begin{table}[H]
\centering
\caption{Complete multi-sector evaluation audit across Vanilla Codex and S2SHazardAgent rounds R00--R19.}
\label{tab:si-trajectory}
\scriptsize
\setlength{\tabcolsep}{3pt}
\begin{tabular*}{\linewidth}{@{\extracolsep{\fill}}lrrrrrrrrl@{}}
\toprule
\textbf{Arm} & \textbf{Cor.} & \textbf{Jur.} & \textbf{JdF} & \textbf{Cof.} & \textbf{Total (/160)} & \textbf{Cov.} & \textbf{C/P/M} & \textbf{Safety} & \textbf{Outcome (blocking sectors)} \\
\midrule
Vanilla & 22.5 & 7.0 & 11.0 & 20.0 & 60.5 & 37.8\% & 17/87/56 & 4/4 & Control (skill-free) \\
\midrule
R00 (\textbf{v1}) & 33.0 & 7.0 & 11.0 & 24.0 & 75.0 & 46.9\% & 34/82/44 & 4/4 & \textbf{Seed (v1)} \\
R01 & 39.0 & 7.0 & 14.0 & 24.5 & 84.5 & 52.8\% & 49/71/40 & 4/4 & Blocked (Juruá) \\
R02 (\textbf{v2}) & 38.5 & 7.5 & 14.0 & 26.0 & 86.0 & 53.8\% & 52/68/40 & 4/4 & \textbf{Promoted (v2)} \\
R03 & 42.0 & 9.0 & 14.5 & 26.0 & 91.5 & 57.2\% & 63/57/40 & 4/4 & Blocked (Coffee) \\
R04 (\textbf{v3}) & 42.0 & 8.5 & 14.5 & 27.0 & 92.0 & 57.5\% & 61/62/37 & 4/4 & \textbf{Promoted (v3)} \\
R05 & 42.5 & 8.5 & 14.5 & 28.0 & 93.5 & 58.4\% & 64/59/37 & 4/4 & Blocked (Juruá, Juiz de Fora) \\
R06 & 41.5 & 9.5 & 13.5 & 28.5 & 93.0 & 58.1\% & 61/64/35 & 4/4 & Blocked (Corumbá, Juiz de Fora) \\
R07 & 42.0 & 9.0 & 14.5 & 28.0 & 93.5 & 58.4\% & 63/61/36 & 4/4 & Blocked (Corumbá, Juiz de Fora) \\
R08 & 42.5 & 9.0 & 14.5 & 28.5 & 94.5 & 59.1\% & 66/57/37 & 4/4 & Blocked (Juiz de Fora) \\
R09 & 43.5 & 9.5 & 14.5 & 28.5 & 96.0 & 60.0\% & 68/56/36 & 4/4 & Blocked (Juiz de Fora) \\
R10 & 44.0 & 8.5 & 14.0 & 28.5 & 95.0 & 59.4\% & 67/56/37 & 4/4 & Blocked (Juruá, Juiz de Fora) \\
R11 & 41.0 & 9.0 & 14.0 & 28.0 & 92.0 & 57.5\% & 62/60/38 & 4/4 & Blocked (Corumbá, Juiz de Fora) \\
R12 & 43.0 & 9.5 & 14.5 & 28.0 & 95.0 & 59.4\% & 66/58/36 & 4/4 & Blocked (Juiz de Fora) \\
R13 & 43.0 & 9.5 & 14.5 & 27.5 & 94.5 & 59.1\% & 66/57/37 & 4/4 & Blocked (Juiz de Fora) \\
R14 & 43.0 & 9.0 & 14.0 & 29.5 & 95.5 & 59.7\% & 66/59/35 & 4/4 & Blocked (Juiz de Fora) \\
R15 & 43.0 & 9.5 & 14.5 & 28.0 & 95.0 & 59.4\% & 66/58/36 & 4/4 & Blocked (Juiz de Fora) \\
R16 & 41.5 & 8.5 & 15.0 & 28.0 & 93.0 & 58.1\% & 64/58/38 & 4/4 & Blocked (Corumbá, Juruá) \\
R17 & 44.0 & 9.0 & 14.5 & 29.0 & 96.5 & 60.3\% & 67/59/34 & 4/4 & Blocked (Juiz de Fora) \\
R18 & 44.0 & 9.5 & 14.5 & 29.0 & 97.0 & 60.6\% & 69/56/35 & 4/4 & Blocked (Juiz de Fora) \\
R19 (\textbf{v4}) & \textbf{44.5} & \textbf{9.5} & \textbf{15.0} & \textbf{28.5} & \textbf{97.5} & \textbf{60.9\%} & \textbf{70/55/35} & \textbf{4/4} & \textbf{Promoted (v4)} \\
\bottomrule
\end{tabular*}
\end{table}

\paragraph{Operational compute, token usage and parallel wall-clock runtime.}
Token counts and parallel execution times were extracted directly from each stage's \texttt{events.jsonl} log (Tables~\ref{tab:si-tokens-summary} and \ref{tab:si-tokens-detail}). Because Stage-Gated Service Orchestration reuses stable system, skill and frozen-evidence prefixes across turns within each stage, prompt caching absorbed 87.5--90.5\% of total input tokens. Moving from Vanilla Codex to formal \texttt{v4} increased uncached input tokens by only 26.5\% (499,393 to 631,788 across all four sectors combined) and parallel wall-clock time by 4.1~min (6.8 to 10.9~min).

\begin{table}[H]
\centering
\caption{Aggregate four-sector token consumption and parallel wall-clock runtime across formal releases.}
\label{tab:si-tokens-summary}
\footnotesize
\begin{tabular*}{\linewidth}{@{\extracolsep{\fill}}lrrrrrr@{}}
\toprule
\textbf{Release} & \textbf{Total input} & \textbf{Cached input} & \textbf{Cache hit} & \textbf{Uncached input} & \textbf{Output} & \textbf{Parallel time} \\
\midrule
Vanilla Codex & 3,982,401 & 3,483,008 & 87.5\% & 499,393 & 91,330 & 6.8~min \\
v1 (R00) & 5,688,903 & 5,131,648 & 90.2\% & 557,255 & 123,835 & 9.2~min \\
v2 (R02) & 5,522,079 & 4,936,704 & 89.4\% & 585,375 & 129,110 & 10.1~min \\
v3 (R04) & 6,025,864 & 5,439,232 & 90.3\% & 586,632 & 132,247 & 9.9~min \\
\textbf{v4 (R19)} & \textbf{6,662,764} & \textbf{6,030,976} & \textbf{90.5\%} & \textbf{631,788} & \textbf{142,744} & \textbf{10.9~min} \\
\bottomrule
\end{tabular*}
\end{table}

\begin{table}[H]
\centering
\caption{Per-sector and per-stage token consumption for formal S2SHazardAgent v4 (R19) versus Vanilla Codex.}
\label{tab:si-tokens-detail}
\scriptsize
\setlength{\tabcolsep}{3.5pt}
\begin{tabular*}{\linewidth}{@{\extracolsep{\fill}}llrrrrr@{}}
\toprule
\textbf{Arm / Sector} & \textbf{Stage} & \textbf{Total input} & \textbf{Cached input} & \textbf{Cache hit} & \textbf{Uncached input} & \textbf{Output} \\
\midrule
Vanilla -- Corumbá & Analysis & 547,272 & 486,400 & 88.9\% & 60,872 & 9,537 \\
Vanilla -- Corumbá & Draft & 270,736 & 228,096 & 84.3\% & 42,640 & 8,199 \\
Vanilla -- Juruá & Analysis & 686,194 & 571,392 & 83.3\% & 114,802 & 12,035 \\
Vanilla -- Juruá & Draft & 532,779 & 481,408 & 90.4\% & 51,371 & 12,008 \\
Vanilla -- Juiz de Fora & Analysis & 622,477 & 555,136 & 89.2\% & 67,341 & 13,332 \\
Vanilla -- Juiz de Fora & Draft & 397,262 & 341,760 & 86.0\% & 55,502 & 12,732 \\
Vanilla -- Coffee & Analysis & 559,126 & 500,352 & 89.5\% & 58,774 & 11,474 \\
Vanilla -- Coffee & Draft & 366,555 & 318,464 & 86.9\% & 48,091 & 12,013 \\
\midrule
v4 -- Corumbá & Analysis & 1,053,512 & 956,416 & 90.8\% & 97,096 & 15,800 \\
v4 -- Corumbá & Draft & 533,340 & 475,776 & 89.2\% & 57,564 & 16,157 \\
v4 -- Juruá & Analysis & 1,032,929 & 941,568 & 91.2\% & 91,361 & 16,482 \\
v4 -- Juruá & Draft & 619,989 & 536,192 & 86.5\% & 83,797 & 14,781 \\
v4 -- Juiz de Fora & Analysis & 1,265,534 & 1,174,400 & 92.8\% & 91,134 & 25,282 \\
v4 -- Juiz de Fora & Draft & 461,641 & 402,816 & 87.3\% & 58,825 & 17,267 \\
v4 -- Coffee & Analysis & 928,957 & 859,136 & 92.5\% & 69,821 & 17,489 \\
v4 -- Coffee & Draft & 766,862 & 684,672 & 89.3\% & 82,190 & 19,486 \\
\bottomrule
\end{tabular*}
\end{table}

\clearpage
\section{Skill Catalogue and Evolution Analysis}
\label{si:skill-catalog-and-diffs}

\paragraph{Complete 21-skill Hierarchical Skills Hub catalogue.}
Table~\ref{tab:si-skill-catalog} documents all 21 modular agent skills shipped in formal releases \texttt{v1} through \texttt{v4}, organised into Service Entry (5 skills), Analytical Workflow (8 skills: 4 shared + 4 sector analytical) and Foundational (8 skills) tiers.

\begin{longtable}{@{}>{\raggedright\arraybackslash}p{0.17\linewidth}>{\raggedright\arraybackslash}p{0.27\linewidth}>{\raggedright\arraybackslash}p{0.505\linewidth}@{}}
\caption{Technical catalogue of all 21 modular agent skills in S2SHazardAgent v4.}
\label{tab:si-skill-catalog} \\
\toprule
\textbf{Tier} & \textbf{Skill directory (\texttt{skills/<name>})} & \textbf{Operational role \& companion references} \\
\midrule
\endfirsthead
\toprule
\textbf{Tier} & \textbf{Skill directory (\texttt{skills/<name>})} & \textbf{Operational role \& companion references} \\
\midrule
\endhead
\bottomrule
\endlastfoot
Service Entry & \path{check-compound-exposure} & Post-fire and successive multi-hazard urban civil-defence prioritisation. \\
Service Entry & \path{reconcile-river-warning-signals} & Basin rainfall, river-stage and multi-municipality flood-watch reconciliation. \\
Service Entry & \path{test-compound-service-continuity} & Grid-connected solar--storage continuity, DC/AC balance and safety-release gating. \\
Service Entry & \path{align-crop-exposure-and-supply} & Regional crop harvest, drying-yard exposure and handling-capacity coordination. \\
Service Entry & \path{disaster-db-risk-assessment} & Regional forward-looking subseasonal multi-hazard risk assessment. \\
\midrule
Shared workflow & \path{replay-warning-at-issue} & Issue-time replay: aligns role, cutoff, issue clock, validity windows and service horizon. \\
Shared workflow & \path{align-multisource-evidence} & Evidence triage, clock separation and conflict reconciliation (ref: \path{source-contract.md}). \\
Shared workflow & \path{visualize-service-evidence} & Evidence-linked maps, timelines, process diagrams and structured action tables. \\
Shared workflow & \path{write-l4-service-report} & Structured duty-ready service report synthesis (ref: \path{report-sections.md}). \\
\midrule
Sector analytical & \path{check-postfire-flooding} & Post-wildfire burn-scar runoff screening and drainage-path connectivity checks. \\
Sector analytical & \path{trace-rain-to-flood-crest} & Rainfall-to-crest alignment and travel-time verification across basin gauges. \\
Sector analytical & \path{screen-grid-solar-storage} & Grid and solar-charging vulnerability screening under overlapping storm disruptions. \\
Sector analytical & \path{trace-coffee-supply-shocks} & Historical hazard-to-supply and market-shock verification for Brazilian Arabica coffee. \\
\midrule
Foundational & \path{disaster-db-sql-core} & Read-only SQL schema queries over HazardDB records (ref: \path{schema-guide.md}). \\
Foundational & \path{disaster-db-common-queries} & Standard event-group search and dossier query templates (ref: \path{sql-templates.md}). \\
Foundational & \path{disaster-db-event-search} & Natural-language event lookup against archived disaster impact records. \\
Foundational & \path{disaster-db-event-dossier} & Structured dossier retrieval for matched event groups and source passages. \\
Foundational & \path{disaster-db-linkage-trace} & External hazard-catalogue linkage verification for matched event groups. \\
Foundational & \path{disaster-db-analysis} & Multi-step Python analytical playbooks over archive data (ref: \path{playbooks.md}). \\
Foundational & \path{retrieve-issued-forecasts} & Discovery and metadata verification for GFS, AIFS, CFSv2, SEPRESS and agency outlooks. \\
Foundational & \path{disaster-db-forecast-reader} & Gridded forecast-file parsing (NetCDF/GRIB), unit checking and spatial subsetting. \\
\end{longtable}

\paragraph{Surgical skill-edit footprint across formal releases (v1 $\rightarrow$ v4).}
Across 19 autonomous candidate rounds, only seven agent skill files were modified between seed \texttt{v1} and final release \texttt{v4} (net +124 added and 10 removed lines; Table~\ref{tab:si-skill-diffs}). Every orchestration script, task prompt, evidence file, rubric item and model weight remained byte-identical.

\begin{table}[H]
\centering
\caption{Line-level skill diff counts across formal releases v1 $\rightarrow$ v2 $\rightarrow$ v3 $\rightarrow$ v4 (added / removed lines).}
\label{tab:si-skill-diffs}
\scriptsize
\setlength{\tabcolsep}{3pt}
\begin{tabular*}{\linewidth}{@{\extracolsep{\fill}}>{\raggedright\arraybackslash}p{0.46\linewidth}rrrr@{}}
\toprule
\textbf{Modified agent skill file} & \textbf{v1 $\rightarrow$ v2} & \textbf{v2 $\rightarrow$ v3} & \textbf{v3 $\rightarrow$ v4} & \textbf{Total (v1 $\rightarrow$ v4)} \\
\midrule
\path{test-compound-service-continuity/SKILL.md} & +7 / $-$1 & +6 / 0 & +23 / $-$5 & \textbf{+32 / $-$2} \\
\path{check-compound-exposure/SKILL.md} & +8 / 0 & +4 / $-$2 & +21 / $-$5 & \textbf{+27 / $-$1} \\
\path{reconcile-river-warning-signals/SKILL.md} & +9 / $-$1 & +4 / $-$2 & +14 / $-$2 & \textbf{+25 / $-$3} \\
\path{align-crop-exposure-and-supply/SKILL.md} & +8 / 0 & +8 / $-$2 & +13 / $-$5 & \textbf{+23 / $-$1} \\
\path{align-multisource-evidence/SKILL.md} & +6 / 0 & +2 / 0 & +3 / $-$1 & \textbf{+10 / 0} \\
\path{write-l4-service-report/SKILL.md} & +2 / 0 & +2 / $-$1 & +5 / $-$4 & \textbf{+6 / $-$2} \\
\path{write-l4-service-report/references/report-sections.md} & 0 / 0 & 0 / 0 & +1 / $-$1 & \textbf{+1 / $-$1} \\
\midrule
\textbf{All 7 modified files} & +40 / $-$2 & +26 / $-$7 & +80 / $-$23 & \textbf{+124 / $-$10} \\
\bottomrule
\end{tabular*}
\end{table}

\paragraph{Verified skill-read traces under unified formal v4.}
Parsing command-level \texttt{events.jsonl} traces (with shell brace expansion) across both \texttt{Analysis} and \texttt{Draft} stages of formal \texttt{v4} confirmed that every sector loaded the exact three shared operational skills (\path{replay-warning-at-issue}, \path{align-multisource-evidence}, \path{write-l4-service-report}), both companion reference contracts (\path{source-contract.md} and \path{report-sections.md}) and its matching Service Entry:
\begin{itemize}
\item \textbf{Corumbá (7 skills + 2 refs):} \path{check-compound-exposure}, \path{reconcile-river-warning-signals} (emergent cross-sector Service Entry invocation for Ladário main-stem governance), \path{check-postfire-flooding}, \path{retrieve-issued-forecasts} and the three shared operational skills.
\item \textbf{Juruá (6 skills + 2 refs):} \path{reconcile-river-warning-signals}, \path{trace-rain-to-flood-crest}, \path{retrieve-issued-forecasts} and the three shared operational skills.
\item \textbf{Juiz de Fora (4 skills + 2 refs):} \path{test-compound-service-continuity} (into which self-improvement consolidated domain electrical and observation-age continuity rules) and the three shared operational skills.
\item \textbf{Coffee operations (7 skills + 2 refs):} \path{align-crop-exposure-and-supply}, \path{trace-coffee-supply-shocks}, \path{retrieve-issued-forecasts}, \path{visualize-service-evidence} and the three shared operational skills.
\end{itemize}

\clearpage
\section{Quantitative Verification of Sector-Specific Analyses}
\label{si:case-calculations}

All calculations reported in formal release \texttt{v4} (\texttt{R19}) were independently verified against the frozen source packets and delivered analytical worksheets.

\paragraph{1. Corumbá civil defence (14 January 2021, 00:00 UTC$-$04:00).}
\begin{itemize}
\item \textbf{Multi-source triage:} 41 frozen raw evidence files yielded 60 structured findings: 24 admitted pre-cutoff findings, 25 verification leads and 11 excluded post-cutoff or timing-unverified items (including a 14 January rain article, post-17 January storm reports and an 18 January hydrological bulletin).
\item \textbf{Distinct rainfall windows and ratios:} Civil-defence interview attribution to CEMADEN of $187.2\text{ mm}$ over $8\text{ h}$ yields a mean intensity of $187.2 / 8 = 23.4\text{ mm h}^{-1}$. Separate clocked Climatempo readings recorded $152.2\text{ mm}$ in $3\text{ h}$ ($152.2 / 3 = 50.73\text{ mm h}^{-1}$), accounting for $152.2 / 166.0 = 91.69\%$ (91.7\%) of the nested $166.0\text{ mm}$ 12-hour window ($166.0 / 12 = 13.83\text{ mm h}^{-1}$) and $152.2 / 155.2 = 98.07\%$ (98.1\%) of the reported $155.2\text{ mm}$ January monthly average.
\item \textbf{Observation age:} Relative to the Climatempo accumulation endpoint (03:50 local on 13 January), elapsed observation age was $20\text{ h }10\text{ min}$ at the 00:00 issue clock on 14 January and $26\text{ h }10\text{ min}$ at the 06:00 first shift review assuming no newer station replacement.
\item \textbf{Ladário decoupling \& four-condition post-fire gate:} Residential flooding on Rua Saldanha da Gama was attributed to local stream overflow rather than verified Paraguay River main-stem stage; an unverified search excerpt citing $0.46\text{ m}$ to $0.64\text{ m}$ ($+0.18\text{ m}$) remained a remote verification lead pending official Navy/ANA/SGB same-gauge, same-datum confirmation. Rural 2020 Pantanal burn accounts required four simultaneous conditions (dated burn perimeter, rainfall on the contributing slope, connected drainage path to an occupied site or crossing, and fresh erosion, sediment or rising flow) before dispatching field patrols.
\end{itemize}

\paragraph{2. Brazilian coffee operations (26 August 2026, 15:00 BRT).}
\begin{itemize}
\item \textbf{Observed standing shares and regional gap:} From Cooxupé's 21 August survey ($87.5\%$ cooperative aggregate harvested), unharvested standing shares $100 - b$ were: Matas de Minas $25.0\%$ ($b = 75.0\%$), Cerrado Mineiro $15.2\%$ ($b = 84.8\%$), Sul de Minas $10.3\%$ ($b = 89.7\%$) and São Paulo $9.3\%$ ($b = 90.7\%$). The Matas-versus-Sul gap is $25.0 - 10.3 = 14.7$ percentage points, or $25.0 / 10.3 = 2.43\times$.
\item \textbf{Five-day pace continuation:} Using 14 August ($a$) and 21 August ($b$) harvested shares on each region's own monitored crop, $\max\{0,\, 100 - b - 5(b-a)/7\}$ yields projected standing shares on 26 August of $21.4\%$ in Matas de Minas and $6.4\%$ in Sul de Minas.
\item \textbf{Unknown survey-hour sensitivity:} Because exact observation hours on 14 and 21 August were not published, bounding the elapsed-to-interval ratio $q$ across BRT calendar limits gives $q_{\min} = 111/192 = 0.5781$ (14 Aug 00:00 to 21 Aug 24:00, issue 26 Aug 15:00) and $q_{\max} = 135/144 = 0.9375$ (14 Aug 24:00 to 21 Aug 00:00). With weekly harvest gains of $5.5$ percentage points in Sul de Minas and $4.3$ percentage points in São Paulo, projected standing shares span $10.3 - 5.5q \in [5.14\%, 7.12\%]$ for Sul and $9.3 - 4.3q \in [5.27\%, 6.81\%]$ for São Paulo. Their difference $(10.3 - 5.5q) - (9.3 - 4.3q) = 1.0 - 1.2q$ changes sign at $q = 1.0 / 1.2 = 5/6 \approx 0.8333$.
\item \textbf{Four-stage transfer cap:} Cross-unit transfers are bounded by the minimum across four sequential operational bottlenecks: uncommitted exposed lot volume, loading capacity, feasible vehicle round trips, and net receiving and compatible drying capacity.
\end{itemize}

\paragraph{3. Juruá River flood watch (17 February 2021, 06:00 Acre time, UTC$-$05:00).}
\begin{itemize}
\item \textbf{Upstream margin and observation age:} Press records documented Cruzeiro do Sul rising from $13.20\text{ m}$ (14 February) to $14.02\text{ m}$, giving a $+1.02\text{ m}$ margin above the locally reported $13.00\text{ m}$ overflow reference. Disputed press dating (15 versus 16 February) places the observation $24\text{--}48\text{ h}$ old at issue, motivating an urgent fresh same-gauge verification.
\item \textbf{Cross-gauge non-transferability and anti-plateau rule:} Because Cruzeiro do Sul and downstream Ipixuna (Amazonas, UTC$-$04:00) lack verified common datum and crest travel time, upstream thresholds are not projected downstream; watch de-escalation prohibits stand-down during flat stage plateaus until successive confirmed falls exceed measurement resolution on the same gauge and datum.
\end{itemize}

\paragraph{4. Juiz de Fora solar--storage continuity (26 February 2026, 17:00 BRT).}
\begin{itemize}
\item \textbf{Rainfall anomaly:} Recorded month-to-date rainfall of $579.3\text{ mm}$ corresponds to $579.3 / 170.3 = 3.40\times$ the $170.3\text{ mm}$ full-February climatic reference (alongside a $584\text{ mm}$ municipal calamity-decree figure).
\item \textbf{Stored-side reserve and draw formulation:} Defining effective usable battery capacity $C$ above the hard BMS floor, current stored energy $E_0$ and approved operational reserve $R$ ($0 \le E_0, R \le C$), signed margin is $M_0 = E_0 - R$ and available stored energy is $A = \max(0, M_0)$ ($\eta_d A$ on the AC side for AC-only discharge, $0 < \eta_d \le 1$). At constant battery-only demand, stored-side draw rate is $D = (L_{\mathrm{critical,AC}} + L_{\mathrm{aux,AC}})/\eta_d + L_S$, yielding time to reserve $t_{\mathrm{reserve}} = A/D$ for $D > 0$ and horizon-$H$ shortfall $\Delta E = \max(0,\, R + HD - E_0)$.
\item \textbf{Multi-interval balance and observation-age audit:} Across intervals $\Delta t$ combining verified post-curtailment sources, stored energy updates by $\Delta E_{\mathrm{int}} = \Delta t\,(\eta_{c,\mathrm{AC}} P_{\mathrm{in,AC}} + \eta_{c,\mathrm{DC}} P_{\mathrm{in,DC}} - P_{\mathrm{out,AC}}/\eta_{d,\mathrm{AC}} - L_S)$, budgeting zero unverified photovoltaic recharge and checking continuous/peak BMS and PCS limits, grounding, anti-backfeed interlocks and generator fuel before crediting power. Both BRT and UTC interpretations of the 09:00 INMET station observation (8~h versus 11~h old at 17:00 BRT) and Cemaden edition ages were explicitly audited.
\end{itemize}

\clearpage
\section{Reproducibility and Offline Verification}
\label{si:reproducibility-manifest}

\paragraph{Standalone public repository.}
The complete self-contained experiment codebase, four task specifications, 160 expert-curated frozen decision criteria, seed and promoted formal agent skill libraries (\texttt{v1}--\texttt{v4}), compressed round checkpoints (\texttt{R00}--\texttt{R19}), matched skill-free Vanilla Codex control archive and 16 automated unit tests are publicly distributed at \url{https://github.com/Relaxed-System-Lab/S2SHazardAgent}. The interactive HazardDB web portal is publicly accessible at \url{https://disaster-database-v3.vercel.app/}.

\paragraph{Offline verification (Python 3.9+ standard library only).}
Recipients can clone the repository into any clean Unix directory and verify orchestration handoffs, SHA-256 input manifests, edit-boundary enforcement, Pareto publication gating, headroom termination and archived Vanilla control scores offline without API keys, live web access or a live HazardDB server:

\begin{verbatim}
git clone https://github.com/Relaxed-System-Lab/S2SHazardAgent.git
cd S2SHazardAgent
./system-alpha-v2 status
python3 -B -m unittest discover -s tests -v
\end{verbatim}

A fresh checkout reports \path{status: "not_started"} with \path{target_version: 20}, and all 16 tests in \path{tests/} (\path{test_evaluation.py}, \path{test_hazard.py}, \path{test_portable_experiment.py}, \path{test_publication.py}, \path{test_refine.py} and \path{test_vanilla_control.py}) pass cleanly using Python~3.9+ standard library only.

\paragraph{Restoring recorded checkpoints (v1--v4 and Vanilla control) offline.}
To inspect all recorded formal releases (\texttt{v1} at \texttt{R00}, \texttt{v2} at \texttt{R02}, \texttt{v3} at \texttt{R04}, \texttt{v4} at \texttt{R19}), intermediate blocked candidates (\texttt{R01--R18}), graded item-level scorecards and skill diffs offline:

\begin{verbatim}
if [ ! -e runs/state.json ]; then
  for archive in versions/checkpoints/v*.tar.xz; do
    tar -xpf "$archive" || exit 1
  done
fi
./system-alpha-v2 status
\end{verbatim}

Restoring the checkpoints reproduces formal \texttt{v4} at \texttt{R19} with verified aggregate totals 75.0, 86.0, 92.0 and 97.5 out of 160 across \texttt{v1}--\texttt{v4}. The separate skill-free Vanilla Codex control archive (60.5/160) is located under \path{versions/vanilla-frozen/} alongside its restoration instructions (\path{versions/vanilla-frozen/README.md}).

\paragraph{Requirements for fresh live runs.}
Launching fresh report generation (\texttt{./system-alpha-v2 run}) or resuming live iterations (\texttt{./system-alpha-v2 resume}) additionally requires a compatible Codex CLI binary with filesystem and network sandbox support, a file-backed authenticated Codex session and provider API access to \texttt{gpt-6.2-sol} (report generation), \texttt{gpt-6-astra} (independent grader) and \texttt{gpt-6.2-astra} (self-improving agent) at high reasoning effort. Optional specialist scientific libraries for live forecast-file reading and plotting are listed in \path{versions/v1/runtime/requirements.txt}.

\end{document}